%% file: iclr2027_conference.tex
\pdfoutput=1
\documentclass{article} %
\usepackage{iclr2027_conference,times}
\font\iclrtenhv=cmr10 at 8pt

\input{math_commands.tex}

\usepackage{amsmath,amssymb,amsthm,mathtools}
\usepackage{booktabs}
\usepackage{graphicx}
\usepackage{algorithm}
\usepackage{algorithmic}
\usepackage{enumitem}
\usepackage{microtype}
\usepackage{xcolor}
\usepackage{tcolorbox}
\tcbuselibrary{skins}
\usepackage{hyperref}
\usepackage{url}

\makeatletter
\renewcommand\section{\@startsection{section}{1}{\z@}{-1.5ex \@plus -0.3ex \@minus -0.2ex}{0.6ex \@plus 0.1ex}{\large\sc\raggedright}}
\renewcommand\subsection{\@startsection{subsection}{2}{\z@}{-1.1ex \@plus -0.2ex \@minus -0.2ex}{0.4ex \@plus 0.1ex}{\normalsize\sc\raggedright}}
\renewcommand\paragraph{\@startsection{paragraph}{4}{\z@}{0.9ex \@plus 0.2ex \@minus 0.1ex}{-0.8em}{\normalsize\bf}}
\makeatother
\allowdisplaybreaks
\definecolor{inknavy}{HTML}{304E70}
\definecolor{accent}{HTML}{167366}
\definecolor{slaterule}{HTML}{526C87}
\definecolor{resultpaper}{HTML}{F8F9FB}
\definecolor{hairline}{HTML}{C6D1DC}
\hypersetup{hidelinks}
\newtheoremstyle{result}{0pt}{0pt}{\itshape}{}{\bfseries}{.}{0.45em}{}
\newtheoremstyle{premise}{5pt plus 1pt}{4pt plus 1pt}{\normalfont}{}{\bfseries}{.}{0.45em}{}
\theoremstyle{result}
\newtheorem{theorem}{Theorem}
\newtheorem{lemma}{Lemma}
\newtheorem{proposition}{Proposition}
\theoremstyle{premise}
\newtheorem{definition}{Definition}
\newtheorem{assumption}{Assumption}
\tcbset{resultstyle/.style={
 enhanced, sharp corners, boxrule=0pt, frame hidden, colback=resultpaper,
 borderline west={1.2pt}{0pt}{slaterule},
 boxsep=0pt, left=8pt, right=5pt, top=5pt, bottom=5pt,
 before skip=7pt, after skip=7pt, fontupper=\normalsize,
 before upper={\setlength{\emergencystretch}{1em}}}}
\tcolorboxenvironment{theorem}{resultstyle}
\tcolorboxenvironment{proposition}{resultstyle}
\tcolorboxenvironment{lemma}{resultstyle,interior hidden,top=2pt,bottom=2pt}
\usetikzlibrary{arrows.meta}
\newcommand{\figuretype}{\small\setlength{\abovecaptionskip}{6pt}\setlength{\belowcaptionskip}{0pt}}
\title{The Winner's Curse in\\Recursive Self-Improvement}

\author{Erfan Darzi$^{1,2}$, \quad Buse Demir$^{1}$ \\[4pt]
$^{1}$Harvard University \quad $^{2}$Massachusetts Institute of Technology
}

\iclrfinalcopy

\begin{document}

\maketitle
\pagestyle{fancy}
\lhead{\small The Winner's Curse in Recursive Self-Improvement}
\rhead{}
\thispagestyle{fancy}
\raggedbottom

\begin{abstract}
Self-improving code agents choose among $K$ edits evaluated on $m$ tasks. Using the largest observed gain as evidence for an edit can overstate its value. Double-Checked Acceptance selects a winner on each half of a validation batch and evaluates it on the other half. For a fixed candidate pool and fresh i.i.d.\ tasks, the average score is unbiased for the average true gain of the two winners before acceptance. Its mean-squared error (MSE) around that target cannot exceed single-split MSE around the single winner's gain. Conditioning on acceptance can reintroduce bias. In an independent Gaussian score model, we derive the exact MSE and show how requiring agreement trades fewer harmful commits for more abstentions. Across 12 independent 15-step runs on HumanEval+ and Polyglot with Claude Sonnet 4 and GPT-4o, Double-Checked Acceptance reduces per-step confirmation bias from $+3.90\text{--}4.37$ percentage points to within $[-0.54, +0.23]$ percentage points of zero and improves held-out solve rate by $+6.58$ to $+8.80$ percentage points (Consensus, $p \le 0.0195$) and $+6.88$ to $+8.33$ percentage points (Argmax, $p \le 0.0044$) over pooled greedy acceptance. Compared directly against single-split holdout, cross-fitting cuts confirmation MSE by $28\text{--}51\%$ at $K = 8$ (mean empirical ratio $0.62$ across all $K \in \{2, 4, 8, 16\}$), raises keep-precision from $45.7\text{--}58.0\%$ to $64.3\text{--}84.4\%$, and improves held-out solve rate by $+4.30$ to $+5.92$ percentage points (Consensus) and $+3.05$ to $+6.50$ percentage points (Argmax) at $K = 8$ ($+4.83$~pp pooled for Consensus, $t = 4.52$; $+4.43$~pp pooled for Argmax, $t = 5.38$ across all $48$ paired runs) and $+1.50$ to $+6.31$ percentage points at $K = 16$ across all four settings.
\end{abstract}

\section{Introduction}
\label{sec:intro}

Autonomous code agents increasingly rely on iterative self-modification to improve their own software scaffolds, including system prompts, repository navigation tools, test-generation harnesses, and error-recovery logic \citep{hu2025automated,zhang2025aflow,jiang2025aide,zhang2026darwin}. At each self-improvement step $t$, the current agent scaffold $a_t$ proposes $K$ candidate modifications $a_{t,1}, \dots, a_{t,K}$, evaluates every candidate alongside $a_t$ on a validation set $D$ of $m$ task instances, and commits the candidate with the highest empirical pass-rate improvement if that improvement exceeds a margin $\tau \ge 0$. When accepted edits genuinely improve generalization, chaining 10 to 20 self-modification steps yields substantial gains on software engineering and program synthesis benchmarks \citep{wang2026huxley,liu2026mendel}.

Maximizing noisy scores can favor candidates whose validation errors are unusually positive. This is the optimizer's curse \citep{capen1971competitive,thaler1988anomalies,smith2006optimizer}, also studied as maximization bias in reinforcement learning \citep{hasselt2010double,vanhasselt2016deep}. For equal true gains and independent Gaussian errors of variance $\sigma^2/m$, the expected overstatement grows as $\Theta(\sigma\sqrt{\ln K/m})$. A higher threshold can reduce false commits at the cost of missed improvements. A single holdout split \citep{cox1975note,zrnic2023post} decouples selection and evaluation but uses only half the tasks for confirmation.

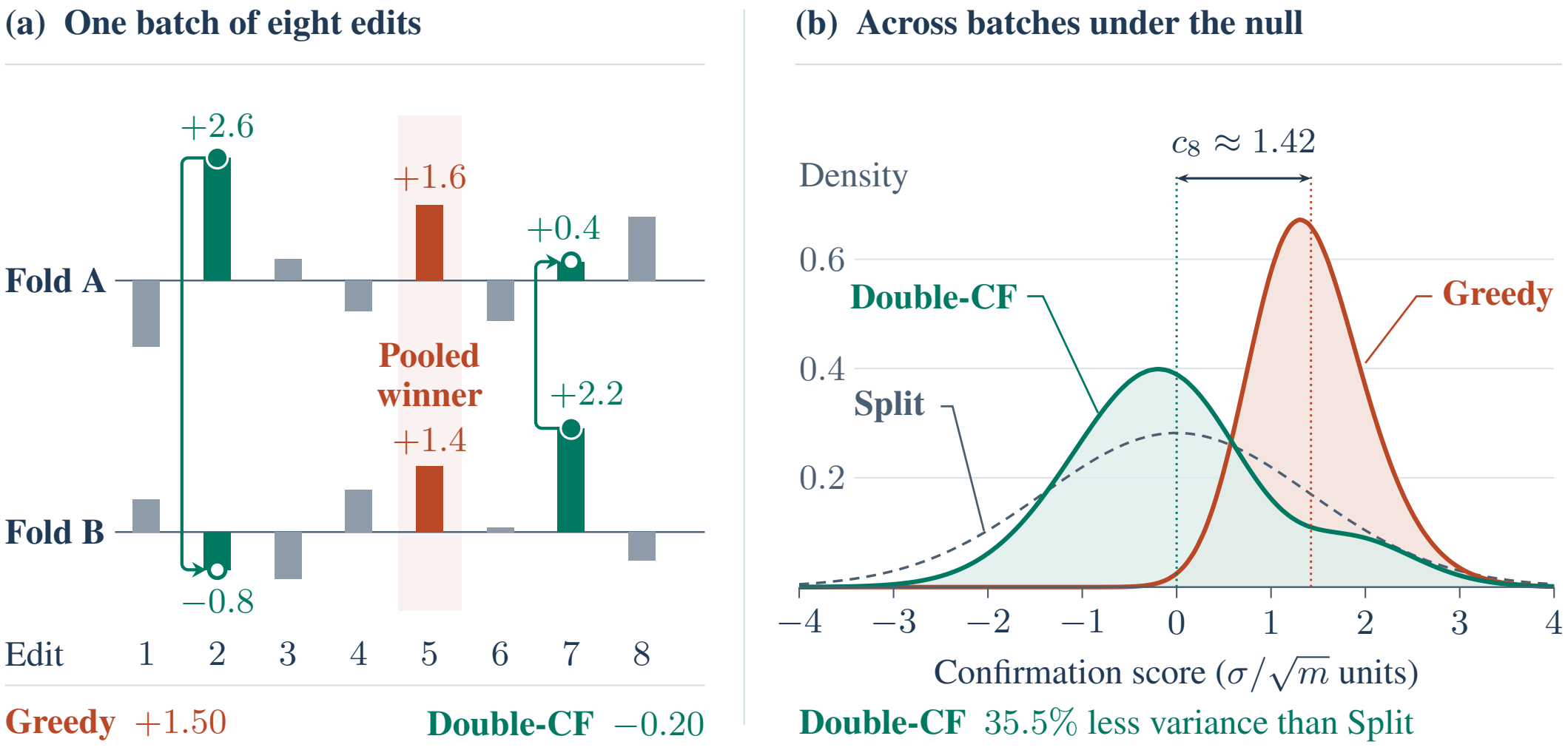
\begin{figure}[tb]
\figuretype
\centering
\definecolor{figink}{HTML}{203A55}
\definecolor{figmuted}{HTML}{4B5F73}
\definecolor{figgreen}{HTML}{007962}
\definecolor{figrust}{HTML}{BA4827}
\definecolor{figgrid}{HTML}{D4DEE5}
\begin{tikzpicture}[x=1pt,y=1pt,inner sep=0pt,outer sep=0pt,
 font=\footnotesize,text=figink,
 panel/.style={font=\small\bfseries,anchor=west},
 smallnum/.style={font=\footnotesize},
 swap/.style={figgreen,line width=.8pt,-{Stealth[length=3.6pt,width=3.9pt]}}]
\node[panel] at (0,178) {(a)\enspace One batch of eight edits};
\node[panel] at (201,178) {(b)\enspace Across batches under the null};
\draw[figgrid,line width=.45pt] (0,168)--(178,168) (201,168)--(396,168);
\draw[figgrid,line width=.4pt] (188,0)--(188,182);
\fill[figrust!7] (100,29) rectangle (116,155);
\foreach \base/\name in {113/A,49/B}{
 \node[anchor=west,font=\footnotesize\bfseries] at (0,\base) {Fold \name};
 \draw[figmuted,line width=.45pt] (28,\base)--(178,\base);
}
\foreach \k/\va/\vb in {1/-1.4/0.7,2/2.6/-0.8,3/0.45/-1.0,4/-0.65/0.9,5/1.6/1.4,6/-0.85/0.1,7/0.4/2.2,8/1.35/-0.6}{
 \pgfmathsetmacro{\cx}{18+18*\k}
 \def\barink{figink!50}
 \ifnum\k=5 \def\barink{figrust}\fi
 \ifnum\k=2 \def\barink{figgreen}\fi
 \ifnum\k=7 \def\barink{figgreen}\fi
 \foreach \base/\v in {113/\va,49/\vb}{
   \fill[\barink] ({\cx-3.4},\base) rectangle ({\cx+3.4},{\base+12*\v});
 }
 \node[smallnum] at (\cx,18) {$\k$};
}
\node[anchor=west] at (0,18) {Edit};
\draw[swap] [rounded corners=1.6pt] (51.3,144.2)--(45,144.2)--(45,39.4)--(51.2,39.4);
\draw[swap] [rounded corners=1.6pt] (141.3,75.4)--(135,75.4)--(135,117.8)--(141.2,117.8);
\foreach \x/\y in {54/144.2,144/75.4}{
 \filldraw[fill=figgreen,draw=white,line width=.6pt] (\x,\y) circle (2.65pt);}
\foreach \x/\y in {54/39.4,144/117.8}{
 \filldraw[fill=white,draw=figgreen,line width=1pt] (\x,\y) circle (2.1pt);}
\foreach \x/\y/\score in {54/152/+2.6,148/84/+2.2,142/126/+0.4,54/31/-0.8}{
 \node[figgreen] at (\x,\y) {$\score$};}
\node[figrust] at (108,139) {$+1.6$};
\node[figrust] at (108,72) {$+1.4$};
\node[figrust,font=\footnotesize\bfseries,align=center] at (108,89) {Pooled\\winner};
\draw[figgrid] (0,10)--(178,10);
\node[anchor=west,figrust] at (0,0) {\textbf{Greedy}\enspace $+1.50$};
\node[anchor=east,figgreen] at (178,0) {\textbf{Double-CF}\enspace $-0.20$};
\begin{scope}[shift={(298,35)}]
\def\greedycoords{(-96.00,0.0000) (-93.60,0.0000) (-91.20,0.0000) (-88.80,0.0000) (-86.40,0.0000) (-84.00,0.0000)
(-81.60,0.0000) (-79.20,0.0000) (-76.80,0.0000) (-74.40,0.0000) (-72.00,0.0000) (-69.60,0.0000)
(-67.20,0.0000) (-64.80,0.0000) (-62.40,0.0000) (-60.00,0.0000) (-57.60,0.0000) (-55.20,0.0000)
(-52.80,0.0000) (-50.40,0.0000) (-48.00,0.0000) (-45.60,0.0000) (-43.20,0.0000) (-40.80,0.0000)
(-38.40,0.0000) (-36.00,0.0000) (-33.60,0.0000) (-31.20,0.0000) (-28.80,0.0001) (-26.40,0.0002)
(-24.00,0.0007) (-21.60,0.0021) (-19.20,0.0062) (-16.80,0.0169) (-14.40,0.0432) (-12.00,0.1042)
(-9.60,0.2362) (-7.20,0.5042) (-4.80,1.0149) (-2.40,1.9288) (0.00,3.4658) (2.40,5.8970)
(4.80,9.5157) (7.20,14.5866) (9.60,21.2773) (12.00,29.5875) (14.40,39.2951) (16.80,49.9394)
(19.20,60.8530) (21.60,71.2414) (24.00,80.2944) (26.40,87.3047) (28.80,91.7670) (31.20,93.4376)
(33.60,92.3463) (36.00,88.7633) (38.40,83.1354) (40.80,76.0092) (43.20,67.9543) (45.60,59.5025)
(48.00,51.1052) (50.40,43.1117) (52.80,35.7650) (55.20,29.2098) (57.60,23.5084) (60.00,18.6598)
(62.40,14.6183) (64.80,11.3098) (67.20,8.6458) (69.60,6.5332) (72.00,4.8818) (74.40,3.6082)
(76.80,2.6384) (79.20,1.9090) (81.60,1.3670) (84.00,0.9688) (86.40,0.6797) (88.80,0.4720)
(91.20,0.3245) (93.60,0.2208) (96.00,0.1488)}
\def\cfcoords{(-96.00,0.0213) (-93.60,0.0316) (-91.20,0.0464) (-88.80,0.0675) (-86.40,0.0972) (-84.00,0.1386)
(-81.60,0.1957) (-79.20,0.2736) (-76.80,0.3787) (-74.40,0.5189) (-72.00,0.7040) (-69.60,0.9455)
(-67.20,1.2571) (-64.80,1.6549) (-62.40,2.1569) (-60.00,2.7829) (-57.60,3.5548) (-55.20,4.4954)
(-52.80,5.6278) (-50.40,6.9747) (-48.00,8.5569) (-45.60,10.3919) (-43.20,12.4925) (-40.80,14.8648)
(-38.40,17.5066) (-36.00,20.4056) (-33.60,23.5382) (-31.20,26.8681) (-28.80,30.3459) (-26.40,33.9089)
(-24.00,37.4824) (-21.60,40.9807) (-19.20,44.3103) (-16.80,47.3726) (-14.40,50.0686) (-12.00,52.3032)
(-9.60,53.9901) (-7.20,55.0571) (-4.80,55.4508) (-2.40,55.1403) (0.00,54.1209) (2.40,52.4160)
(4.80,50.0782) (7.20,47.1887) (9.60,43.8552) (12.00,40.2082) (14.40,36.3954) (16.80,32.5728)
(19.20,28.8952) (21.60,25.5035) (24.00,22.5127) (26.40,20.0009) (28.80,18.0008) (31.20,16.4981)
(33.60,15.4343) (36.00,14.7168) (38.40,14.2322) (40.80,13.8627) (43.20,13.5013) (45.60,13.0633)
(48.00,12.4938) (50.40,11.7694) (52.80,10.8948) (55.20,9.8972) (57.60,8.8176) (60.00,7.7033)
(62.40,6.6001) (64.80,5.5481) (67.20,4.5779) (69.60,3.7099) (72.00,2.9545) (74.40,2.3135)
(76.80,1.7824) (79.20,1.3517) (81.60,1.0096) (84.00,0.7431) (86.40,0.5391) (88.80,0.3858)
(91.20,0.2723) (93.60,0.1897) (96.00,0.1305)}
\def\splitcoords{(-96.00,0.7182) (-93.60,0.8750) (-91.20,1.0607) (-88.80,1.2795) (-86.40,1.5357) (-84.00,1.8339)
(-81.60,2.1792) (-79.20,2.5766) (-76.80,3.0312) (-74.40,3.5483) (-72.00,4.1328) (-69.60,4.7897)
(-67.20,5.5232) (-64.80,6.3374) (-62.40,7.2352) (-60.00,8.2191) (-57.60,9.2902) (-55.20,10.4485)
(-52.80,11.6927) (-50.40,13.0197) (-48.00,14.4250) (-45.60,15.9023) (-43.20,17.4434) (-40.80,19.0385)
(-38.40,20.6758) (-36.00,22.3419) (-33.60,24.0218) (-31.20,25.6992) (-28.80,27.3567) (-26.40,28.9758)
(-24.00,30.5377) (-21.60,32.0232) (-19.20,33.4136) (-16.80,34.6904) (-14.40,35.8363) (-12.00,36.8355)
(-9.60,37.6737) (-7.20,38.3388) (-4.80,38.8210) (-2.40,39.1133) (0.00,39.2112) (2.40,39.1133)
(4.80,38.8210) (7.20,38.3388) (9.60,37.6737) (12.00,36.8355) (14.40,35.8363) (16.80,34.6904)
(19.20,33.4136) (21.60,32.0232) (24.00,30.5377) (26.40,28.9758) (28.80,27.3567) (31.20,25.6992)
(33.60,24.0218) (36.00,22.3419) (38.40,20.6758) (40.80,19.0385) (43.20,17.4434) (45.60,15.9023)
(48.00,14.4250) (50.40,13.0197) (52.80,11.6927) (55.20,10.4485) (57.60,9.2902) (60.00,8.2191)
(62.40,7.2352) (64.80,6.3374) (67.20,5.5232) (69.60,4.7897) (72.00,4.1328) (74.40,3.5483)
(76.80,3.0312) (79.20,2.5766) (81.60,2.1792) (84.00,1.8339) (86.40,1.5357) (88.80,1.2795)
(91.20,1.0607) (93.60,0.8750) (96.00,0.7182)}
\foreach \h in {27.8,55.6,83.4}{
 \draw[figgrid,line width=.32pt] (-82,\h)--(96,\h);}
\foreach \h/\v in {27.8/0.2,55.6/0.4,83.4/0.6}{
 \node[anchor=west,figmuted] at (-96,\h) {$\v$};}
\node[anchor=west,figmuted] at (-96,104) {Density};
\fill[figrust!14] plot[smooth] coordinates {\greedycoords} -- (96,0)--(-96,0)--cycle;
\fill[figgreen!13,opacity=.80] plot[smooth] coordinates {\cfcoords} -- (96,0)--(-96,0)--cycle;
\draw[figmuted,line width=.65pt,dash pattern=on 2.5pt off 1.8pt] plot[smooth] coordinates {\splitcoords};
\draw[figrust,line width=1.15pt] plot[smooth] coordinates {\greedycoords};
\draw[figgreen,line width=1.15pt] plot[smooth] coordinates {\cfcoords};
\draw[figmuted,line width=.45pt] (-96,0)--(96,0);
\foreach \k in {-4,...,4}{
 \draw[figmuted,line width=.4pt] ({24*\k},0)--++(0,-2.8);
 \node[smallnum] at ({24*\k},-9) {$\k$};}
\draw[figgreen,line width=.55pt,densely dotted] (0,0)--(0,105);
\draw[figrust,line width=.55pt,densely dotted] (34.166,0)--(34.166,105);
\draw[figink,line width=.6pt,{Stealth[length=3pt]}-{Stealth[length=3pt]}] (0,104)--(34.166,104);
\node at (17.083,113) {$c_8\approx1.42$};
\node[figgreen,anchor=west,font=\footnotesize\bfseries] at (-83,74) {Double-CF};
\draw[figgreen,line width=.52pt] (-38,74)--(-34,74)--(-20,44.3);
\node[figmuted,anchor=west,font=\footnotesize\bfseries] at (-82,46) {Split};
\draw[figmuted,line width=.52pt] (-60,46)--(-57,46)--(-49,14.3);
\node[figrust,anchor=east,font=\footnotesize\bfseries] at (96,74) {Greedy};
\draw[figrust,line width=.52pt] (65,74)--(61,74)--(48,57);
\node at (0,-22) {Confirmation score ($\sigma/\sqrt m$ units)};
\node[anchor=west,figgreen] at (-96,-35) {\textbf{Double-CF}\enspace $35.5\%$ less variance than Split};

\end{scope}
\end{tikzpicture}
\caption{\small\textbf{Why a neutral edit can look like an improvement.} All scores use pooled standard errors, and all eight edits have zero true gain. \textbf{(a)} In this example, edit 5 wins on pooled scores. The two half-sample winners (solid dots) score $-0.8$ and $+0.4$ on the opposite halves (open dots). \textbf{(b)} Under Gaussian noise, Greedy averages $c_8$ before gating. Split and Double-CF average zero, with variances $2$ and $1+c_8^2/7$, respectively.}
\label{fig:overview}
\end{figure}

We propose \textbf{Double-Checked Acceptance} (\texttt{Double-CF}), inspired by double estimation \citep{hasselt2010double} and cross-fitting \citep{chernozhukov2018double}. Each half selects a winner. Swapping halves for evaluation gives two scores, $S_A$ and $S_B$, whose average drives the gate (Figure~\ref{fig:overview}). Argmax chooses the winner with the higher confirmation score subject to a sign check. Consensus requires the same winner on both halves.

We distinguish score estimation from the decision to commit. Theorem~\ref{thm:unbiased} gives a distribution-free identity for the reduction in confirmation MSE. Lemma~\ref{lem:ibp} and Proposition~\ref{prop:variance} quantify the dependence between the two errors in a Gaussian model. Theorem~\ref{thm:drift} gives a finite-pool condition for positive drift and explains why Consensus can limit losses even as its keep-precision vanishes. Across 12 independent runs on HumanEval+ and Polyglot with Claude Sonnet 4 and GPT-4o (Tables~\ref{tab:main}--\ref{tab:fanout}, Figure~\ref{fig:results}), \texttt{Double-CF} shows small pre-gate score discrepancies ($-0.54$ to $+0.23$~pp vs.\ $+3.90$ to $+4.37$~pp for pooled greedy), improves held-out solve rate by $+6.58$ to $+8.80$~pp over pooled greedy ($p \le 0.0195$ for Consensus, $p \le 0.0044$ for Argmax), and, compared with single-split holdout, cuts confirmation MSE by $28\text{--}51\%$ at $K = 8$, raises keep-precision by $+16.2\text{--}38.7$~pp, and improves held-out solve rate by $+4.30\text{--}5.92$~pp (Consensus) and $+3.05\text{--}6.50$~pp (Argmax) at $K = 8$ ($+4.83$~pp and $+4.43$~pp pooled across $48$ paired runs) and $+1.50\text{--}6.31$~pp at $K = 16$ across all four settings.

\section{Related Work}
\label{sec:related}

\paragraph{Self-Improving Code Agents and Scaffold Evolution.}
The vision of self-referential systems that rewrite their own code dates back to speculative ultraintelligent machines \citep{good1966speculations}, G\"odel machines \citep{schmidhuber2007godel}, and AI-generating algorithms \citep{clune2019aigas}. Modern large language model (LLM) agents relax formal proof obligations into empirical validation on benchmark tasks, building on test-time repeated sampling and verification \citep{li2022alphacode,lightman2024verify,brown2024monkeys,snell2025scaling}, iterative self-refinement and self-debugging \citep{shinn2023reflexion,madaan2023selfrefine,chen2024selfdebug,gou2024critic,huang2024cannot,kumar2025score}, self-bootstrapped training \citep{zelikman2022star,chen2024spin,yuan2024selfrewarding,huang2025sharpening}, software engineering agent interfaces \citep{yang2024sweagent,jimenez2024swebench}, and automated workflow design \citep{hu2025automated,zhang2025aflow}. Recent recursive self-improvement and evolutionary coding frameworks, including STOP \citep{zelikman2023stop}, Eureka \citep{ma2024eureka}, FunSearch \citep{romeraparedes2024mathematical}, AlphaEvolve \citep{novikov2025alphaevolve}, The AI Scientist \citep{lu2024scientist,yamada2025scientist}, G\"odel Agent \citep{yin2025godel}, SICA \citep{robeyns2025self}, AIDE \citep{jiang2025aide,srikanth2026recursive}, clade-level heuristic search \citep{lai2026clade}, and the Darwin, Huxley, Mendel, and Red Queen G\"odel Machines \citep{zhang2026darwin,wang2026huxley,liu2026mendel,iacob2026red}, generate $K$ candidate code diffs from a parent agent and retain improvements based on validation benchmark scores. While these works innovate on tree search, clade-level credit assignment, and evolutionary archive diversity, they rely on pooled validation scores that reuse the same task instances to select and accept edits. We study how the commit rule affects selection bias and the probability of accepting a harmful edit.

\paragraph{Winner's Curse, Double Estimation, and Sample Splitting.}
Selection bias induced by maximizing over noisy estimates was first characterized as the winner's curse in common-value auctions \citep{capen1971competitive,thaler1988anomalies} and formalized in decision analysis and empirical Bayes estimation as the optimizer's curse \citep{smith2006optimizer,efron2011tweedie,iyengar2023optimizer}. In reinforcement learning, \citet{hasselt2010double} introduced Double Q-learning to decouple action selection from value evaluation across two independent estimators, a principle extended to deep Q-networks \citep{vanhasselt2016deep} and continuous actor-critic control \citep{fujimoto2018addressing}. In statistics and econometrics, data splitting \citep{cox1975note,fithian2014optimal,rasines2023splitting} and cross-fitting \citep{chernozhukov2018double} eliminate own-observation bias when estimating treatment effects or conducting post-selection inference on winners \citep{zrnic2023post,andrews2024inference}. Unlike value-function bootstrapping over millions of transitions or asymptotic semiparametric inference, self-improving code agents operate on discrete paired pass/fail outcomes over small validation batches ($m \in [16, 128]$) across sequential commit steps. We derive exact non-asymptotic Gaussian boundary integrals for the cross-selection covariance matrix $M_{i,j}(\bm{\Delta})$ and derive the resulting strict reduction in pre-gate confirmation MSE under this model.

\paragraph{Adaptive Data Analysis, Reusable Holdouts, and Anytime-Valid Gates.}
Reusing a validation set across sequential queries is the core problem of adaptive data analysis \citep{dwork2015preserving,dwork2015reusable}. Information-theoretic and compression analyses show that adaptive selection bias is controlled by the mutual information or description length of the selected candidate on the validation sample \citep{russo2016controlling,russo2020how,bertran2026what}. Reusable holdouts \citep{dwork2015preserving,blum2015ladder} and sequential tests \citep{wald1945sequential,howard2021time,waudbysmith2024estimating} address repeated queries or monitoring. Our guarantees concern one step with fresh data. Repartitioning previously queried tasks does not restore independence from earlier decisions.

\section{Problem Setup and Double-Checked Acceptance}
\label{sec:method}

We consider an iterative self-modifying code agent evolving over discrete steps $t = 0, 1, \dots, T-1$ on a task distribution $\gP$ over benchmark instances $x \in \gX$. At step $t$, the parent agent scaffold $a_t$ (comprising system prompts, tool definitions, and verification logic) generates $K \ge 2$ candidate code modifications $a_{t,1}, \dots, a_{t,K}$. Executing any agent $a$ on instance $x \in \gX$ produces a binary pass/fail indicator $y(a, x) \in \{0, 1\}$ determined by the benchmark's unit-test suite.

\begin{definition}[Paired gains and empirical means]
\label{def:paired}
Fix step $t$ and parent scaffold $a_t$. For each candidate $k \in [K] := \{1, \dots, K\}$ and instance $x \in \gX$, the paired per-instance gain is $d_k(x) := y(a_{t,k}, x) - y(a_t, x) \in \{-1, 0, +1\}$, with true expected held-out gain $\Delta_k := \E_{x \sim \gP}[d_k(x)] \in [-1, 1]$ and gain vector $\bm{\Delta} := (\Delta_1, \dots, \Delta_K)^\top$. By convention, candidate $k = 0$ denotes retaining the unmodified parent $a_t$, with $d_0(x) \equiv 0$ and $\Delta_0 := 0$. Let $D = (x_1, \dots, x_m) \stackrel{\mathrm{i.i.d.}}{\sim} \gP^m$ be a validation batch of even size $m \ge 2$, partitioned uniformly at random into two disjoint halves $D_A = \{x_1, \dots, x_{m/2}\}$ and $D_B = \{x_{m/2+1}, \dots, x_m\}$ of size $m/2$. The half-split and pooled empirical gains are
\begin{equation}
\label{eq:emp_gains}
\hat{\Delta}_k^{(A)} := \frac{2}{m}\sum_{x \in D_A} d_k(x), \quad
\hat{\Delta}_k^{(B)} := \frac{2}{m}\sum_{x \in D_B} d_k(x), \quad
\hat{\Delta}_k := \frac{1}{m}\sum_{x \in D} d_k(x) = \frac{1}{2}\bigl(\hat{\Delta}_k^{(A)} + \hat{\Delta}_k^{(B)}\bigr),
\end{equation}
with estimation errors $\xi_{h,k} := \hat{\Delta}_k^{(h)} - \Delta_k$ for $h \in \{A, B\}$ and $\xi_k := \hat{\Delta}_k - \Delta_k = \frac{1}{2}(\xi_{A,k} + \xi_{B,k})$.
\end{definition}

Measuring paired differences $d_k(x) = y(a_{t,k}, x) - y(a_t, x)$ compares the two scaffolds on the same tasks. Crucially, every acceptance rule we compare observes the exact same $m \times (K+1)$ matrix of binary pass/fail outcomes $\{y(a_{t,k}, x)\}_{k \in \{0,\dots,K\},\, x \in D}$; the rules differ solely in how they aggregate those outcomes to select and certify a commit $\hat{k} \in \{0, 1, \dots, K\}$.

\begin{definition}[Acceptance rules]
\label{def:mechanisms}
Fix an acceptance margin $\tau \ge 0$, and let $k_{\mathrm{G}}^\star := \argmax_{k \in [K]} \hat{\Delta}_k$, $k_A^\star := \argmax_{k \in [K]} \hat{\Delta}_k^{(A)}$, and $k_B^\star := \argmax_{k \in [K]} \hat{\Delta}_k^{(B)}$, with ties broken by independent uniform random permutations (Appendix~\ref{app:notation}). Define the swapped out-of-fold confirmation scores and cross-fitted confirmation statistic by
\begin{equation}
\label{eq:cf_stat}
S_A := \hat{\Delta}_{k_A^\star}^{(B)} = \Delta_{k_A^\star} + \xi_{B,k_A^\star}, \qquad
S_B := \hat{\Delta}_{k_B^\star}^{(A)} = \Delta_{k_B^\star} + \xi_{A,k_B^\star}, \qquad
\hat{\Delta}_{\mathrm{CF}} := \frac{1}{2}\bigl(S_A + S_B\bigr).
\end{equation}
We compare four commit rules, each returning a selected index $\hat{k}_{\gM} \in \{0, \dots, K\}$ and a certification statistic $\hat{S}_{\gM}$:
\begin{enumerate}[label=(\alph*), leftmargin=1.6em, itemsep=2pt, topsep=3pt, parsep=0pt]
\item \emph{Pooled Greedy Acceptance} (\texttt{Greedy}) sets $\hat{S}_{\mathrm{G}} := \hat{\Delta}_{k_{\mathrm{G}}^\star}$ and commits $k_{\mathrm{G}} := k_{\mathrm{G}}^\star \cdot \mathbb{I}\{\hat{\Delta}_{k_{\mathrm{G}}^\star} \ge \tau\}$.
\item \emph{Single-Split Holdout} (\texttt{Split}) uses $D_A$ for selection and $D_B$ for confirmation, setting $\hat{S}_{\mathrm{Split}} := S_A$ and committing $k_{\mathrm{Split}} := k_A^\star \cdot \mathbb{I}\{S_A \ge \tau\}$.
\item \emph{Cross-Fitted Double-Checked Acceptance, Argmax variant} (\texttt{Double-CF}, default) sets $\hat{S}_{\mathrm{CF}} := \hat{\Delta}_{\mathrm{CF}}$ and commits $k_{\mathrm{CF}} := k_{\mathrm{CF}}^\star \cdot \mathbb{I}\{\hat{\Delta}_{\mathrm{CF}} \ge \tau\} \cdot \mathbb{I}\{\min(S_A, S_B) \ge 0\}$, where $k_{\mathrm{CF}}^\star := k_A^\star$ if $S_A \ge S_B$ and $k_{\mathrm{CF}}^\star := k_B^\star$ otherwise.
\item \emph{Cross-Fitted Double-Checked Acceptance, Consensus variant} (\texttt{Double-CF-cons}) requires both halves to select the same candidate, committing $k_{\mathrm{CF}\text{-}\mathrm{cons}} := k_A^\star \cdot \mathbb{I}\{k_A^\star = k_B^\star\} \cdot \mathbb{I}\{\hat{\Delta}_{\mathrm{CF}} \ge \tau\}$.
\end{enumerate}
\end{definition}

Figure~\ref{fig:compare} compares the two commit rules in \texttt{Double-CF} (Algorithm~\ref{alg:dca} in Appendix~\ref{app:notation}). Both \texttt{Double-CF} and \texttt{Double-CF-cons} use $\hat{\Delta}_{\mathrm{CF}} = \frac{1}{2}(S_A + S_B)$ to estimate the average true gain $\bar{\Delta}_{\mathrm{CF}} := \frac{1}{2}(\Delta_{k_A^\star} + \Delta_{k_B^\star})$ of the two half-split winners. When $k_A^\star = k_B^\star = k^\star$, $\hat{\Delta}_{\mathrm{CF}} = \frac{1}{2}(\hat{\Delta}_{k^\star}^{(B)} + \hat{\Delta}_{k^\star}^{(A)}) = \hat{\Delta}_{k^\star}$ reduces algebraically to the full-sample pooled mean of $k^\star$. When the winners differ, the average target need not equal the true gain of the edit chosen by Argmax.

\begin{figure}[H]
\figuretype
\centering
\definecolor{mapink}{HTML}{203A55}
\definecolor{mapmute}{HTML}{51667A}
\definecolor{mapgrid}{HTML}{CBD6DF}
\definecolor{mapblue}{HTML}{285B8B}
\definecolor{mapteal}{HTML}{007962}
\definecolor{maprust}{HTML}{AC4929}
\definecolor{mapgray}{HTML}{F2F5F8}
\begin{tikzpicture}[x=1pt,y=1pt,font=\footnotesize,text=mapink,
 inner sep=0pt,outer sep=0pt,
 title/.style={font=\small\bfseries,anchor=west},
 region/.style={align=center,font=\footnotesize\bfseries},
 example/.style={circle,fill=mapink,draw=white,line width=.75pt,
    text=white,font=\footnotesize\bfseries,minimum size=10pt}]
\node[title] at (0,230) {(a)\enspace Different winners};
\node[anchor=east] at (188,230) {$k_A^\star\ne k_B^\star$};
\node[title] at (207,230) {(b)\enspace Same winner};
\node[anchor=east] at (395,230) {$k_A^\star=k_B^\star$};
\draw[mapgrid,line width=.45pt] (0,221)--(188,221) (207,221)--(395,221);
\foreach \origin/\same in {60/0,267/1}{
 \begin{scope}[shift={(\origin,101)},x=18.375pt,y=18.375pt]
 \fill[mapgray] (-2,-2) rectangle (6,6);
 \ifnum\same=0
  \fill[mapblue!15] (0,2)--(0,6)--(6,6)--(6,0)--(2,0)--cycle;
 \else
  \fill[maprust!17] (-2,4)--(-2,6)--(6,6)--(6,-2)--(4,-2)--cycle;
  \fill[mapteal!15] (0,2)--(0,6)--(6,6)--(6,0)--(2,0)--cycle;
 \fi
 \foreach \j in {-1,1,2,3,4,5}{
   \draw[white,line width=.43pt] (\j,-2)--(\j,6) (-2,\j)--(6,\j);
 }
 \draw[mapgrid,line width=.45pt] (-2,-2) rectangle (6,6);
 \draw[mapmute!60,line width=.45pt] (0,-2)--(0,6) (-2,0)--(6,0);
 \draw[mapink,line width=.85pt] (-2,4)--(4,-2);
 \draw[mapink,line width=.8pt] (0,2)--(0,6) (2,0)--(6,0);
 \node[rotate=-45,fill=mapgray,inner sep=1.15pt] at (.69,.69) {$S_A+S_B=2\tau$};
 \ifnum\same=0
  \draw[mapblue,dash pattern=on 2.8pt off 2pt,line width=.72pt] (1,1)--(6,6);
  \node[region,mapblue] at (2.0,4.6) {Argmax\\picks $k_B^\star$};
  \node[region,mapblue] at (4.6,2.0) {Argmax\\picks $k_A^\star$};
 \else
  \node[region,mapteal] at (3.22,3.44) {Both commit\\the same edit};
  \node[region,maprust,rotate=90] at (-.41,4.38) {Consensus only};
  \node[region,maprust] at (4.38,-.41) {Consensus only};
 \fi
 \node[region,mapmute] at (-.38,-.78) {Both keep\\the parent};
 \node[example] at (2,1) {1};
 \node[example] at (-1,4) {2};
 \foreach \j in {-2,-1,0,1,2,3,4,5,6}{
  \draw[mapmute,line width=.42pt] (\j,-2)--++(0,-.1) (-2,\j)--++(-.1,0);
  \node[anchor=north] at (\j,-2.2) {$\j$};
  \node[anchor=east] at (-2.17,\j) {$\j$};
 }
 \node[rotate=90] at (-3.07,2) {$S_B/\tau$};
 \node at (2,-2.96) {$S_A/\tau$};
 \end{scope}}
\draw[mapgrid,line width=.45pt] (0,36)--(395,36);
\foreach \y/\caseid/\scores/\leftout/\rightout/\leftcol/\rightcol in {
 23/1/{(2,\,1)}/{Argmax only}/{Both commit}/mapblue/mapteal,
 7/2/{(-1,\,4)}/{Neither commits}/{Consensus only}/mapmute/maprust}{
 \node[example] at (6,\y) {\caseid};
 \node[anchor=west] at (16,\y) {$(S_A,S_B)/\tau=\scores$};
 \node[anchor=west] at (118,\y) {$\hat{\Delta}_{\mathrm{CF}}=1.5\tau$};
 \node[anchor=west,font=\footnotesize\bfseries,text=\leftcol] at (199,\y) {(a)\enspace \leftout};
 \node[anchor=west,font=\footnotesize\bfseries,text=\rightcol] at (302,\y) {(b)\enspace \rightout};
}
\end{tikzpicture}
\caption{\small\textbf{When do Argmax and Consensus disagree?} The two marked score pairs have the same mean, $1.5\tau$, for $\tau>0$. \textbf{(a)} If the winners differ, Consensus abstains. Argmax requires two nonnegative scores and chooses the edit with the higher score (ties favor $k_A^\star$). \textbf{(b)} If the winners agree, Consensus can accept even with a negative score. Below the solid diagonal, both rules keep the parent.}
\label{fig:compare}
\end{figure}
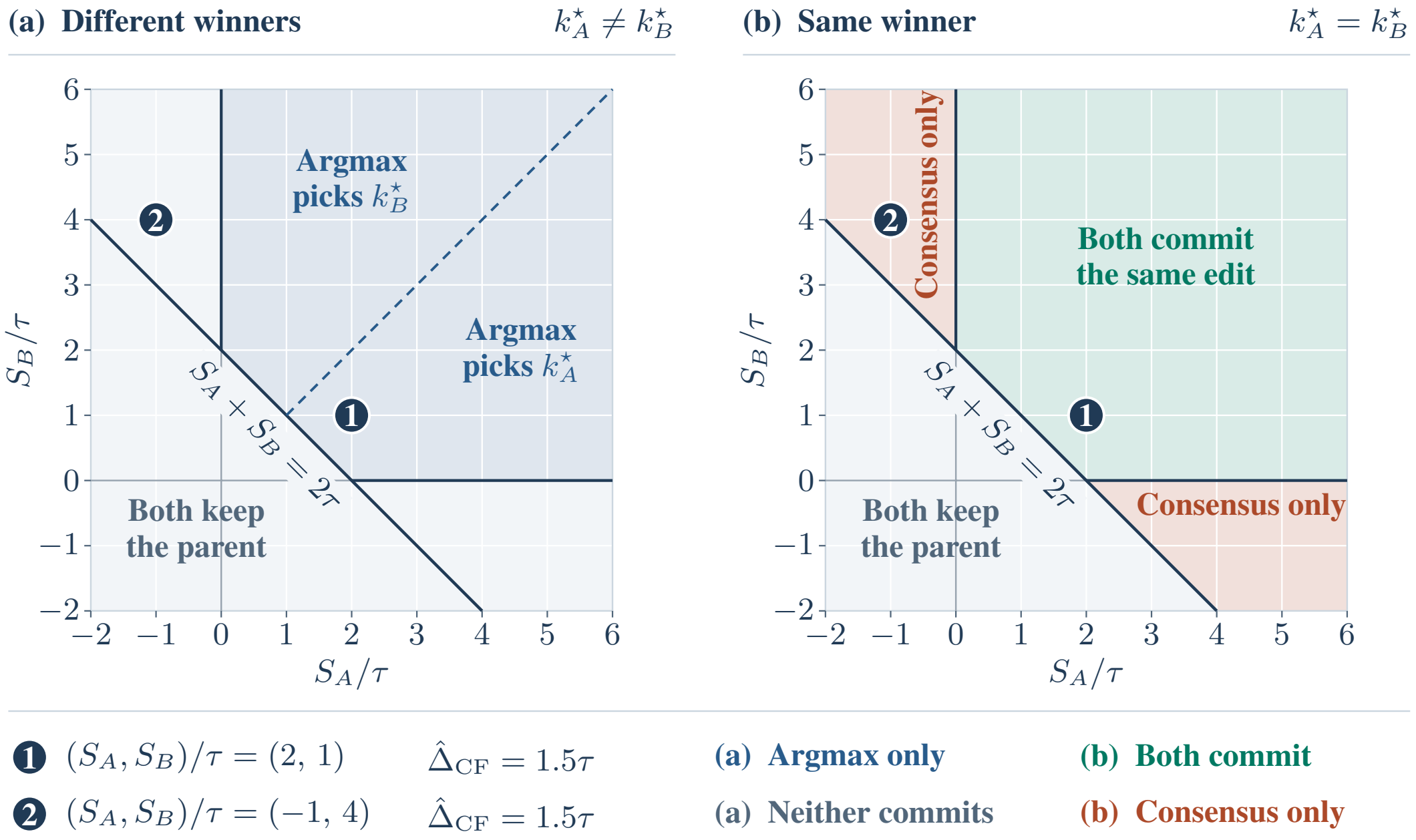

\section{Theoretical Analysis}
\label{sec:theory}

All expectations condition on the parent and proposed edits. The score is evaluated before thresholding. Drift and keep-precision describe decisions after thresholding. Appendix~\ref{app:proofs} gives the proofs.

\begin{definition}[Pre-gate confirmation error, drift and keep-precision]
\label{def:metrics}
For each acceptance mechanism $\gM \in \{\mathrm{G}, \mathrm{Split}, \mathrm{CF},\mathrm{CF}\text{-}\mathrm{cons}\}$ with confirmation statistic $\hat{S}_{\gM}$ and target true gain $\bar{\Delta}_{\gM}$ (where $\bar{\Delta}_{\mathrm{G}} := \Delta_{k_{\mathrm{G}}^\star}$, $\bar{\Delta}_{\mathrm{Split}} := \Delta_{k_A^\star}$, and $\bar{\Delta}_{\mathrm{CF}\text{-}\mathrm{cons}}=\bar{\Delta}_{\mathrm{CF}} := \frac{1}{2}(\Delta_{k_A^\star} + \Delta_{k_B^\star})$), we define the \emph{per-step confirmation bias} $\gB_{\gM}(\bm{\Delta}; K, m) := \E[\hat{S}_{\gM} - \bar{\Delta}_{\gM}]$, the \emph{confirmation mean-squared error} $\mathrm{MSE}_{\gM}(\bm{\Delta}; K, m) := \E[(\hat{S}_{\gM} - \bar{\Delta}_{\gM})^2]$, the \emph{expected single-step held-out drift} $\gD_{\gM}(\bm{\Delta}; K, m, \tau) := \E[\Delta_{\hat{k}_{\gM}}] = \sum_{k=1}^K \Delta_k \sP(\hat{k}_{\gM} = k)$, and, whenever $\sP(\hat{k}_{\gM} \neq 0) > 0$, the \emph{keep-precision} $\gP_{\gM}(\bm{\Delta}; K, m, \tau) := \sP(\Delta_{\hat{k}_{\gM}} > 0 \mid \hat{k}_{\gM} \neq 0)$. Both CF rules use the same pre-gate score. We suppress dependence on the joint law of the scores.
\end{definition}

\begin{assumption}[Independent validation halves]
\label{assump:iid}
Given the history, parent and proposals, draw a fresh i.i.d.\ batch from $\gP$ and randomly partition its indices independently of the outcomes. Let $\pi_A,\pi_B$ be independent uniform tie-breaking permutations independent of the data. Then $(D_A,\pi_A)$ and $(D_B,\pi_B)$ are independent copies. Write $\gF_h=\sigma(D_h,\pi_h)$. Candidate outcomes within a task may be arbitrarily dependent.
\end{assumption}

\begin{assumption}[Gaussian score model]
\label{assump:gaussian}
In a separate model, replace empirical half-means by scores $(\hat{\Delta}^{(h)}_k)_{k=1}^K=\bm{\Delta}+\bm{\xi}_h$ with $\bm{\Delta}\in\R^K$ and $\bm{\xi}_A,\bm{\xi}_B$ independent $\gN(0,\sigma_H^2 I_K)$ vectors, $\sigma_H^2=2\sigma^2/m$, $\sigma>0$. Write $\gF_h=\sigma(\bm{\xi}_h,\pi_h)$, with independent tie breaking as above. The pooled noise has covariance $(\sigma^2/m)I_K$.
\end{assumption}

A finite average of discrete gains cannot be exactly Gaussian. For fixed $K$, the multivariate central limit theorem gives a limiting covariance $\Cov((d_k(x))_{k=1}^K)$ for the scaled errors $\sqrt{m/2}\,\bm{\xi}_h$. Equal variances and independent coordinates are additional modeling choices. All fixed-$m$, large-$K$ limits below concern the Gaussian model alone.

\begin{lemma}[Selection moments under Gaussian noise]
\label{lem:ibp}
Suppose Assumption~\ref{assump:gaussian} holds, and fix $\bm{\Delta} \in \R^K$, $K \ge 2$, and even $m \ge 2$. Let $p_{h,i}(\bm{\Delta}) := \sP(k_h^\star = i)$ and $M_{i,j}(\bm{\Delta}) := \E[\mathbb{I}\{k_h^\star = i\}\,\xi_{h,j}]$ for $i, j \in [K]$.
\begin{enumerate}[label=(\roman*), leftmargin=1.8em, itemsep=2pt, topsep=3pt, parsep=0pt]
\item \textup{Zero row sums.} For every $i \in [K]$, the selection indicator $\mathbb{I}\{k_h^\star = i\}$ is mutually independent of the total noise sum $\sum_{j=1}^K \xi_{h,j}$, and $\sum_{j=1}^K M_{i,j}(\bm{\Delta}) = 0$.
\item \textup{Symmetric boundary integral.} For every distinct pair $i \neq j$, $M_{i,j}(\bm{\Delta}) = M_{j,i}(\bm{\Delta}) < 0$ is given by
\begin{equation}
\label{eq:lemma1_offdiag}
M_{i,j}(\bm{\Delta}) = -\frac{\sigma_H}{\sqrt{2}}\,\phi\left(\frac{\Delta_i - \Delta_j}{\sqrt{2}\sigma_H}\right) \int_{-\infty}^{\infty} \phi(w)\prod_{l \notin \{i, j\}} \Phi\left(\frac{w}{\sqrt{2}} + \frac{\Delta_i + \Delta_j - 2\Delta_l}{2\sigma_H}\right) dw < 0.
\end{equation}
\item \textup{Diagonal entries.} For every $i \in [K]$, $M_{i,i}(\bm{\Delta}) = -\sum_{j \neq i} M_{i,j}(\bm{\Delta}) > 0$. On any homogeneous pool $\bm{\Delta} = \delta\mathbf{1}_K$, $M_{i,i}(\delta\mathbf{1}_K) = \frac{\sigma_H c_K}{K}$ and $M_{i,j}(\delta\mathbf{1}_K) = -\frac{\sigma_H c_K}{K(K-1)}$ for $i \neq j$, where $c_K := \E[\max_{k \in [K]} Z_k]$ for $Z_1, \dots, Z_K \stackrel{\mathrm{i.i.d.}}{\sim} \gN(0, 1)$.
\end{enumerate}
\end{lemma}

\emph{Proof sketch.} Because $\mathbb{I}\{k_h^\star = i\}$ depends only on pairwise differences $\xi_{h,i} - \xi_{h,l}$ ($l \neq i$), whose covariance with $\sum_{j=1}^K \xi_{h,j}$ is $\sigma_H^2 - \sigma_H^2 = 0$, joint normality implies independence and zero row sums. Conditioning on $(Z_l)_{l \neq j}$ and integrating $\int_{-\infty}^{Z_i + (\Delta_i - \Delta_j)/\sigma_H} z_j \phi(z_j)\,dz_j = -\phi(Z_i + \frac{\Delta_i - \Delta_j}{\sigma_H})$ via $\phi'(z) = -z\phi(z)$, then completing the square in the product of the two Gaussian densities, yields Equation~\eqref{eq:lemma1_offdiag} and symmetry. Full proof in Appendix~\ref{app:proof_lem1}. $\hfill\square$

The trace of the pooled version of $M$ gives the expected selection bias. The squared Frobenius norm of the half-sample matrix gives the covariance of the two confirmation errors (Proposition~\ref{prop:variance}). Appendix~\ref{app:proof_lem1} relates both quantities to the curvature of the expected maximum.

\begin{table}[t]
\caption{\textbf{Main comparison across benchmarks and model backbones} ($K = 8$, $m = 64$, $T = 15$, mean $\pm$ std over $N = 12$ splits; per-seed counts in Table~\ref{tab:seed_counts}). \textbf{SR}: final held-out solve rate on $H_r$; \textbf{KP}: keep-precision; \textbf{Bias}: per-step unconditional confirmation bias before gating (pp). Best in \textbf{bold}, second-best \underline{underlined}.}
\label{tab:main}
\centering
{\footnotesize
\setlength{\tabcolsep}{4.0pt}
\renewcommand{\arraystretch}{1.04}
\resizebox{\linewidth}{!}{%
\begin{tabular}{@{}lccc|ccc@{}}
\toprule
& \multicolumn{3}{c|}{\textbf{Claude Sonnet 4}} & \multicolumn{3}{c}{\textbf{GPT-4o}} \\
\cmidrule(lr){2-4} \cmidrule(lr){5-7}
\textbf{Acceptance Method} & \textbf{SR (\%)} & \textbf{KP (\%)} & \textbf{Bias (pp)} & \textbf{SR (\%)} & \textbf{KP (\%)} & \textbf{Bias (pp)} \\
\midrule
\multicolumn{7}{@{}l}{\textit{HumanEval+ ($m = 64,\; N_{\mathrm{HO}} = 100$; Base $a_0$ solves $132/164$ on Claude, $126/164$ on GPT-4o)}} \\
\midrule
Base Scaffold ($a_0$) & $79.92 \pm 2.39$ & --- & --- & $77.42 \pm 2.47$ & --- & --- \\
Pooled Greedy ($\tau = 0.00$) & $81.08 \pm 6.43$ & $48.2 \pm 11.2$ & $+3.83 \pm 1.06$ & $77.67 \pm 5.57$ & $47.2 \pm 9.4$ & $+4.14 \pm 0.43$ \\
Pooled Greedy (AIDE$^2$) & $79.00 \pm 6.95$ & $44.7 \pm 16.7$ & $+4.24 \pm 1.15$ & $75.67 \pm 7.15$ & $42.3 \pm 23.7$ & $+3.90 \pm 1.31$ \\
Reusable Holdout ($\tau_{\mathrm{Lad}}$) & $82.42 \pm 7.04$ & $56.0 \pm 21.8$ & $+3.56 \pm 0.97$ & $78.33 \pm 6.68$ & $51.3 \pm 18.4$ & $+3.30 \pm 0.58$ \\
Sequential Gate (\texttt{CS-Gate}) & $83.83 \pm 5.04$ & $67.5 \pm 21.1$ & $+3.09 \pm 1.05$ & $80.08 \pm 6.64$ & $57.9 \pm 30.2$ & $+2.61 \pm 0.89$ \\
Single-Split Holdout (50/50) & $81.17 \pm 5.31$ & $45.7 \pm 20.9$ & \underline{$+0.08 \pm 1.54$} & $77.50 \pm 6.16$ & $47.8 \pm 26.8$ & \underline{$+0.11 \pm 1.44$} \\
Double-CF ($\tau = 0.00$) & $82.75 \pm 5.05$ & $62.5 \pm 18.6$ & $+0.38 \pm 1.35$ & $81.25 \pm 3.41$ & $60.7 \pm 12.8$ & $+0.16 \pm 1.23$ \\
\textbf{Double-CF (Argmax, Ours)} & \underline{$86.17 \pm 3.74$} & \underline{$79.0 \pm 18.2$} & $-0.09 \pm 1.80$ & $\mathbf{84.00 \pm 3.54}$ & $\mathbf{81.1 \pm 18.1}$ & $-0.21 \pm 1.11$ \\
\textbf{Double-CF (Consensus, Ours)} & $\mathbf{87.08 \pm 3.48}$ & $\mathbf{84.4 \pm 14.9}$ & $\mathbf{+0.06 \pm 0.61}$ & \underline{$82.25 \pm 5.58$} & \underline{$64.3 \pm 34.2$} & $\mathbf{-0.03 \pm 1.44}$ \\
\midrule
\multicolumn{7}{@{}l}{\textit{Polyglot ($m = 64,\; N_{\mathrm{HO}} = 161$; Base $a_0$ solves $102/225$ on Claude, $52/225$ on GPT-4o)}} \\
\midrule
Base Scaffold ($a_0$) & $45.08 \pm 1.62$ & --- & --- & $23.34 \pm 1.55$ & --- & --- \\
Pooled Greedy ($\tau = 0.00$) & $46.84 \pm 7.55$ & $47.6 \pm 19.0$ & $+3.56 \pm 0.91$ & $27.85 \pm 10.47$ & $52.0 \pm 18.4$ & $+4.10 \pm 1.04$ \\
Pooled Greedy (AIDE$^2$) & $46.07 \pm 6.81$ & $44.0 \pm 18.7$ & $+4.37 \pm 0.60$ & $22.67 \pm 8.70$ & $42.7 \pm 21.0$ & $+4.32 \pm 1.39$ \\
Reusable Holdout ($\tau_{\mathrm{Lad}}$) & $50.98 \pm 9.69$ & $55.6 \pm 25.3$ & $+3.63 \pm 1.07$ & $27.02 \pm 10.22$ & $51.2 \pm 24.4$ & $+3.16 \pm 0.94$ \\
Sequential Gate (\texttt{CS-Gate}) & $50.57 \pm 6.30$ & $56.0 \pm 17.7$ & $+3.19 \pm 0.78$ & $27.64 \pm 8.48$ & $52.0 \pm 24.3$ & $+3.48 \pm 1.04$ \\
Single-Split Holdout (50/50) & $49.90 \pm 5.86$ & $55.7 \pm 16.3$ & $+0.08 \pm 1.16$ & $27.17 \pm 5.98$ & $58.0 \pm 25.6$ & \underline{$-0.10 \pm 1.39$} \\
Double-CF ($\tau = 0.00$) & \underline{$53.21 \pm 6.08$} & $\mathbf{73.5 \pm 19.3}$ & $-0.54 \pm 1.32$ & $28.99 \pm 8.75$ & $60.4 \pm 28.3$ & $\mathbf{-0.10 \pm 1.69}$ \\
\textbf{Double-CF (Argmax, Ours)} & $52.95 \pm 6.04$ & $69.0 \pm 20.1$ & $\mathbf{-0.05 \pm 0.83}$ & \underline{$30.33 \pm 5.07$} & \underline{$67.9 \pm 16.4$} & $+0.23 \pm 1.14$ \\
\textbf{Double-CF (Consensus, Ours)} & $\mathbf{54.24 \pm 7.74}$ & \underline{$71.9 \pm 25.3$} & \underline{$+0.07 \pm 0.94$} & $\mathbf{31.47 \pm 6.47}$ & $\mathbf{77.7 \pm 20.2}$ & $-0.54 \pm 0.81$ \\
\bottomrule
\end{tabular}%
}}
\end{table}

\begin{theorem}[Confirmation error and global-null false commits]
\label{thm:unbiased}
Fix $K\ge2$ and even $m\ge2$. Write $U_A=S_A-\Delta_{k_A^\star}$ and $U_B=S_B-\Delta_{k_B^\star}$.
\begin{enumerate}[label=(\roman*), leftmargin=1.8em, itemsep=2pt, topsep=3pt, parsep=0pt]
\item Under either Assumption~\ref{assump:iid} or Assumption~\ref{assump:gaussian}, $\E[U_h\mid\gF_h]=0$ for $h=A,B$. Thus $\gB_{\mathrm{Split}}=\gB_{\mathrm{CF}}=0$ and
\begin{equation}
\label{eq:thm1_unbiased}
\mathrm{MSE}_{\mathrm{CF}}=\mathrm{MSE}_{\mathrm{Split}}-\tfrac14\E[(U_A-U_B)^2].
\end{equation}
\item Under Assumption~\ref{assump:gaussian}, $\gB_{\mathrm{G}}>0$ for every $\bm{\Delta}$. For $\bm{\Delta}=\delta\mathbf{1}_K$, $\gB_{\mathrm{G}}=\sigma c_K/\sqrt m$ and
\begin{equation}
\label{eq:thm1_bounds}
\frac{\sqrt{\ln K}}{3} \le c_K \le \Bigl[\sqrt{2\ln(K/2)} + \frac{\sqrt{2/\pi}}{2\ln(K/2) + 1}\Bigr] < \sqrt{2\ln K}.
\end{equation}
\item Under Assumption~\ref{assump:gaussian} with $\bm{\Delta}=\mathbf0$ and $\tau\ge0$, the false-commit probabilities for fixed $m,\sigma,\tau$ satisfy
\begin{equation}
\label{eq:thm1_fcr}
\sP_{\mathbf{0}}(k_{\mathrm{G}} \neq 0) = 1 - \Phi\Bigl(\frac{\sqrt{m}\tau}{\sigma}\Bigr)^K \xrightarrow{K \to \infty} 1, \qquad
\sP_{\mathbf{0}}(k_{\mathrm{Split}} \neq 0) = 1 - \Phi\Bigl(\frac{\sqrt{m}\tau}{\sqrt{2}\sigma}\Bigr),
\end{equation}
and $\sP_{\mathbf0}(k_{\mathrm{CF}\text{-}\mathrm{cons}}\ne0)\le1/K$. This last bound relies on uniform winner probabilities. More generally, independent half-score vectors, each exchangeable across candidates, with independent uniform tie breaking give the same $1/K$ upper bound under the global null.
\end{enumerate}
\end{theorem}

\emph{Proof sketch.} Evaluate each winner on the independent half. The two errors have equal second moments, so expanding their squared average gives~\eqref{eq:thm1_unbiased}. Lemma~\ref{lem:ibp} applied to pooled noise gives strict positivity. Under the global Gaussian null the two winner indices are independent and uniform, hence agree with probability $1/K$. See Appendix~\ref{app:proof_thm1}. $\hfill\square$

\textbf{What the gate changes.} The scores estimate different targets under Split and CF. Neither unbiasedness nor the MSE comparison carries over automatically to accepted edits. Under the global Gaussian null, agreement alone raises the conditional mean CF score to $\sigma_H c_K>0$. For heterogeneous pools with winner probabilities $p_i$, agreement has probability $\sum_i p_i^2\ge1/K$. Thus the global-null bound need not control false commits when some gains are negative. The agreement bound also does not apply to Argmax.

\begin{assumption}[One signal among decoys]
\label{assump:planted}
Among the $K \ge 2$ candidates at step $t$, candidate $k = 1$ is a genuine improvement with $\Delta_1 = \Delta_+ > \tau \ge 0$, and candidates $k \in \{2, \dots, K\}$ are deleterious decoys with $\Delta_k = -\eta < 0$ for $\eta > 0$.
\end{assumption}

\begin{theorem}[Drift and keep-precision with one beneficial edit]
\label{thm:drift}
Under Assumption~\ref{assump:planted}, write $q_{\gM,\mathrm{sig}}$ and $q_{\gM,\mathrm{dec}}$ for the probabilities of committing the signal and any decoy, respectively. Then $\gD_{\gM}=\Delta_+q_{\gM,\mathrm{sig}}-\eta q_{\gM,\mathrm{dec}}$ and $\gP_{\gM}=q_{\gM,\mathrm{sig}}/(q_{\gM,\mathrm{sig}}+q_{\gM,\mathrm{dec}})$ when defined. Parts (i)--(iii) use Assumption~\ref{assump:gaussian} with fixed $m,\sigma,\Delta_+,\eta,\tau$.
\begin{enumerate}[label=(\roman*), leftmargin=1.8em, itemsep=2pt, topsep=3pt, parsep=0pt]
\item \textup{Pooled Greedy.} The signal and decoy commit probabilities under \texttt{Greedy} are
\begin{align}
\label{eq:q_g_sig}
q_{\mathrm{G},\mathrm{sig}}(K) &= \int_{\frac{\sqrt{m}(\tau - \Delta_+)}{\sigma}}^{\infty} \phi(z)\,\Phi\left(z + \frac{\sqrt{m}(\Delta_+ + \eta)}{\sigma}\right)^{K-1} dz \xrightarrow{K \to \infty} 0, \\
\label{eq:q_g_dec}
q_{\mathrm{G},\mathrm{dec}}(K) &= \int_{\frac{\sqrt{m}(\tau + \eta)}{\sigma}}^{\infty} (K-1)\phi(z)\Phi(z)^{K-2}\Phi\left(z - \frac{\sqrt{m}(\Delta_+ + \eta)}{\sigma}\right) dz \xrightarrow{K \to \infty} 1,
\end{align}
so $\lim_{K \to \infty} \gD_{\mathrm{G}}(K) = -\eta < 0$ and $\lim_{K \to \infty} \gP_{\mathrm{G}}(K) = 0$.
\item \textup{Single-Split.} Letting $p_{A,1}(K) := \sP(k_A^\star = 1)$, $\alpha_{\mathrm{sig}} := \Phi(\frac{\sqrt{m}(\Delta_+ - \tau)}{\sqrt{2}\sigma}) > \frac{1}{2}$, and $\beta_{\mathrm{dec}} := \Phi(-\frac{\sqrt{m}(\eta + \tau)}{\sqrt{2}\sigma}) < \frac{1}{2}$, \texttt{Split} satisfies $q_{\mathrm{Split},\mathrm{sig}}(K) = p_{A,1}(K)\alpha_{\mathrm{sig}}$ and $q_{\mathrm{Split},\mathrm{dec}}(K) = (1 - p_{A,1}(K))\beta_{\mathrm{dec}}$, with $\lim_{K \to \infty} \gD_{\mathrm{Split}}(K) = -\eta\beta_{\mathrm{dec}} > -\frac{\eta}{2} > -\eta$.
\item \textup{Consensus.} For \texttt{Double-CF-cons}, $q_{\mathrm{CF}\text{-}\mathrm{cons},\mathrm{dec}}(K) \le \frac{(1 - p_{A,1}(K))^2}{K-1} \le \frac{1}{K-1}$, yielding the strict large-$K$ drift hierarchy
\begin{equation}
\label{eq:thm2_hierarchy}
\lim_{K \to \infty} \gD_{\mathrm{CF}\text{-}\mathrm{cons}}(K) = 0 > \lim_{K \to \infty} \gD_{\mathrm{Split}}(K) = -\eta\beta_{\mathrm{dec}} > \lim_{K \to \infty} \gD_{\mathrm{G}}(K) = -\eta.
\end{equation}
Keep-precision tends to zero for Greedy, Split and Consensus. Consensus commits with probability tending to zero.
\item \textup{Finite-pool guarantee.} Under either sampling model with Assumption~\ref{assump:planted}, let $b=\sP(k_A^\star=1,\hat\Delta_1^{(A)}\ge\tau)$. Then $\gD_{\mathrm{CF}\text{-}\mathrm{cons}}\ge\Delta_+b^2-\eta(1-b)^2$, strictly positive if $b>\sqrt\eta/(\sqrt{\Delta_+}+\sqrt\eta)$.
\end{enumerate}
\end{theorem}

\emph{Proof sketch.} The Gaussian decoy maximum diverges. Split independently confirms the selected edit. Consensus requires two wins by the same candidate. A change of measure bounds the probability of two signal wins by $o(1/K)$, while the decoy commit probability is asymptotic to $1/K$. For finite pools, two above-threshold signal wins suffice for a signal commit, and a decoy commit requires both halves to miss this event. Appendix~\ref{app:proof_thm2} gives the details and an explicit bounded-gain condition. $\hfill\square$

The limiting drift ordering reflects abstention. We next quantify how much averaging improves pre-gate estimation at finite $K$.

\begin{proposition}[Exact Gaussian confirmation error]
\label{prop:variance}
Under Assumption~\ref{assump:gaussian}, for $\bm{\Delta}\in\R^K$, $K\ge2$ and even $m\ge2$:
\begin{enumerate}[label=(\roman*), leftmargin=1.8em, itemsep=2pt, topsep=3pt, parsep=0pt]
\item \textup{Single-Split error.} $\mathrm{MSE}_{\mathrm{Split}}(\bm{\Delta}; K, m) = \frac{2\sigma^2}{m}$.
\item \textup{Cross-fitted error.} The exact error and bounds are
\begin{equation}
\label{eq:prop1_mse}
\mathrm{MSE}_{\mathrm{CF}}(\bm{\Delta}; K, m) = \frac{\sigma^2}{m} + \frac{1}{2}\|M(\bm{\Delta})\|_F^2, \quad
\frac{\sigma^2}{m} < \mathrm{MSE}_{\mathrm{CF}} < \frac{2\sigma^2}{m} = \mathrm{MSE}_{\mathrm{Split}}.
\end{equation}
\item \textup{Equal means and dominant-signal limit.} On any homogeneous pool $\bm{\Delta} = \delta\mathbf{1}_K$,
\begin{equation}
\label{eq:prop1_homog}
\mathrm{MSE}_{\mathrm{CF}}(\delta\mathbf{1}_K; K, m) = \frac{\sigma^2}{m}\left(1 + \frac{c_K^2}{K - 1}\right) \;\le\; \frac{\sigma^2}{m}\left(1 + \frac{2\ln K}{K - 1}\right) \xrightarrow{K \to \infty} \frac{\sigma^2}{m}.
\end{equation}
Fix $K,m,\sigma,\tau$ and $\Delta_1>\tau$. As $\max_{j\ge2}\Delta_j\to-\infty$ in the Gaussian model, the Consensus commit probability tends to $\Phi(\sqrt m(\Delta_1-\tau)/\sigma)$, exceeding the Split limit $\Phi(\sqrt m(\Delta_1-\tau)/(\sqrt2\sigma))$. This comparison excludes the Argmax sign check.
\end{enumerate}
\end{proposition}

\begin{table}[t]
\caption{\textbf{Candidate fan-out sweep across $K \in \{2, 4, 8, 16\}$} on HumanEval+ with Claude Sonnet 4 ($m = 64$, $N_{\mathrm{HO}} = 100$, $T = 15$, $N = 12$; Base $a_0$ SR is $79.92 \pm 2.39\%$; all four settings in Table~\ref{tab:multi_ksweep}). \textbf{Com.}: committed steps; $\bm{\Delta}$\textbf{SR}: paired 15-step held-out gain (pp); $\bm{\hat{\gB}_{\gM}}$: confirmation bias (pp); \textbf{KP}: keep-precision (\%); \textbf{MSE}: noise-corrected confirmation MSE ($\times 10^{-3}$). Best per $K$ in \textbf{bold}, second-best \underline{underlined}.}
\label{tab:fanout}
\centering
{\footnotesize
\setlength{\tabcolsep}{4.0pt}
\renewcommand{\arraystretch}{1.02}
\resizebox{\linewidth}{!}{%
\begin{tabular}{@{}lcrrrrcc@{}}
\toprule
\textbf{Method} & $\bm{K}$ & \textbf{Com.} & $\bm{\Delta}$\textbf{SR (pp)} & $\bm{\hat{\gB}_{\gM}}$ & \textbf{KP (\%)} & \textbf{MSE} & \textbf{SR (\%)} \\
\midrule
Pooled Greedy (AIDE$^2$) & $2$  & $8.00 \pm 1.91$ & $+2.67 \pm 5.91$ & $+1.95$ & $58.9 \pm 20.8$ & $1.60 \pm 0.38$ & $82.58 \pm 5.78$ \\
Pooled Greedy (AIDE$^2$) & $4$  & $5.83 \pm 1.95$ & $+3.25 \pm 3.55$ & $+2.80$ & $62.7 \pm 13.3$ & $1.94 \pm 0.43$ & $83.17 \pm 4.28$ \\
Pooled Greedy (AIDE$^2$) & $8$  & $8.42 \pm 2.02$ & $-0.92 \pm 7.66$ & $+4.24$ & $44.7 \pm 16.7$ & $3.53 \pm 1.27$ & $79.00 \pm 6.95$ \\
Pooled Greedy (AIDE$^2$) & $16$ & $9.42 \pm 1.31$ & $-2.83 \pm 8.71$ & $+5.33$ & $42.8 \pm 14.4$ & $4.95 \pm 1.27$ & $77.08 \pm 9.33$ \\
\midrule
Single-Split (w/o CF) & $2$  & $5.42 \pm 1.83$ & $-0.25 \pm 5.01$ & $\mathbf{+0.01}$ & $48.5 \pm 28.1$ & $3.29 \pm 1.49$ & $79.67 \pm 6.04$ \\
Single-Split (w/o CF) & $4$  & $5.00 \pm 1.65$ & $+1.25 \pm 6.44$ & \underline{$-0.18$} & $53.2 \pm 25.5$ & $3.00 \pm 1.38$ & $81.17 \pm 5.83$ \\
Single-Split (w/o CF) & $8$  & $5.25 \pm 2.14$ & $+1.25 \pm 4.79$ & \underline{$+0.08$} & $45.7 \pm 20.9$ & $2.62 \pm 0.82$ & $81.17 \pm 5.31$ \\
Single-Split (w/o CF) & $16$ & $4.67 \pm 1.50$ & $+4.92 \pm 3.92$ & $-0.60$ & $68.1 \pm 18.5$ & $3.31 \pm 1.13$ & $84.83 \pm 5.01$ \\
\midrule
\textbf{Double-CF (Argmax)} & $2$  & $5.75 \pm 1.42$ & \underline{$+4.50 \pm 4.66$} & $-0.44$ & $\mathbf{71.5 \pm 20.3}$ & $\mathbf{1.97 \pm 0.93}$ & \underline{$84.42 \pm 4.54$} \\
\textbf{Double-CF (Argmax)} & $4$  & $6.00 \pm 1.81$ & \underline{$+4.25 \pm 6.90$} & $+0.26$ & $\mathbf{68.4 \pm 23.9}$ & $2.36 \pm 0.98$ & \underline{$84.17 \pm 7.22$} \\
\textbf{Double-CF (Argmax)} & $8$  & $4.75 \pm 2.05$ & \underline{$+6.25 \pm 2.96$} & $-0.09$ & \underline{$79.0 \pm 18.2$} & \underline{$2.20 \pm 0.86$} & \underline{$86.17 \pm 3.74$} \\
\textbf{Double-CF (Argmax)} & $16$ & $3.25 \pm 1.29$ & $\mathbf{+7.33 \pm 1.78}$ & \underline{$-0.40$} & $\mathbf{96.7 \pm 7.8}$ & $\mathbf{1.91 \pm 0.68}$ & $\mathbf{87.25 \pm 2.83}$ \\
\midrule
\textbf{Double-CF (Consensus)} & $2$  & $5.75 \pm 1.96$ & $\mathbf{+4.75 \pm 3.57}$ & $\mathbf{-0.05}$ & \underline{$61.5 \pm 14.4$} & \underline{$2.07 \pm 0.66$} & $\mathbf{84.67 \pm 4.54}$ \\
\textbf{Double-CF (Consensus)} & $4$  & $5.17 \pm 1.95$ & $\mathbf{+4.50 \pm 5.55}$ & $\mathbf{-0.17}$ & \underline{$67.2 \pm 21.1$} & $\mathbf{1.93 \pm 0.68}$ & $\mathbf{84.42 \pm 5.33}$ \\
\textbf{Double-CF (Consensus)} & $8$  & $4.50 \pm 1.62$ & $\mathbf{+7.17 \pm 2.95}$ & $\mathbf{+0.06}$ & $\mathbf{84.4 \pm 14.9}$ & $\mathbf{1.77 \pm 0.80}$ & $\mathbf{87.08 \pm 3.48}$ \\
\textbf{Double-CF (Consensus)} & $16$ & $3.25 \pm 2.09$ & \underline{$+6.42 \pm 4.40$} & $\mathbf{+0.16}$ & \underline{$93.5 \pm 16.0$} & \underline{$1.98 \pm 0.90$} & \underline{$86.33 \pm 4.38$} \\
\bottomrule
\end{tabular}%
}}
\end{table}

\emph{Proof sketch.} Expanding $\hat{\Delta}_{\mathrm{CF}} - \bar{\Delta}_{\mathrm{CF}} = \frac{1}{2}(U_A + U_B)$ where $U_A = \xi_{B,k_A^\star}$ and $U_B = \xi_{A,k_B^\star}$, independence of $\gF_A$ and $\gF_B$ yields $\E[U_A U_B] = \sum_{i,j} M_{i,j}(\bm{\Delta})M_{j,i}(\bm{\Delta}) = \|M(\bm{\Delta})\|_F^2$ by Lemma~\ref{lem:ibp}(ii). Because $U_B \mid \gF_A$ takes at most $K$ discrete values whereas $U_A \mid \gF_A \sim \gN(0, \sigma_H^2)$ is continuous, strict Cauchy--Schwarz gives $\E[U_A U_B] < \sigma_H^2 = \frac{2\sigma^2}{m}$. Full proof in Appendix~\ref{app:proof_prop1}. $\hfill\square$

\section{Experiments}
\label{sec:experiments}

\paragraph{Experimental Setup and Benchmarks.}
We evaluate self-improving code agents under strict validation/held-out disjointness on HumanEval+ \citep{chen2021codex,liu2023evalplus} ($164$ Python tasks) and Polyglot \citep{gauthier2024aider,zhang2026darwin,wang2026huxley} ($225$ tasks across C++, Go, Java, JS, Python, and Rust). On the full benchmarks, the base scaffold $a_0$ solves $132/164$ ($80.49\%$) and $102/225$ ($45.33\%$) with Claude Sonnet 4 (\texttt{claude-sonnet-4-20250514}), and $126/164$ ($76.83\%$) and $52/225$ ($23.11\%$) with GPT-4o (\texttt{gpt-4o-2024-08-06}; \citealp{hurst2024gpt4o}). For each run $r \in \{1, \dots, 12\}$ ($N = 12$, natural RNG seed $2026$; per-seed integer task counts in Table~\ref{tab:seed_counts}), we randomly partition the benchmark into a validation pool $D_r$ ($m = 64$) and a disjoint held-out split $H_r$ ($N_{\mathrm{HO}} = 100$ on HumanEval+, $161$ on Polyglot), inducing the hypergeometric baseline spread across $H_r$ ($79.92 \pm 2.39\%$, $77.42 \pm 2.47\%$, $45.08 \pm 1.62\%$, and $23.34 \pm 1.55\%$).

\paragraph{Protocol, Metrics, and Baselines.}
Starting from the shared base scaffold $a_0$ on each paired split $(D_r, H_r)$, every acceptance rule steers its own independent 15-step trajectory: at each step $t \in \{0, \dots, 14\}$, its current parent $a_t$ proposes $K \in \{2, 4, 8, 16\}$ candidates (default $K = 8$, temperature $0.7$) and splits $D_r$ into disjoint folds $D_{A,t}, D_{B,t}$ of size $m/2 = 32$. On $H_r$, we measure empirical held-out gain $\hat{\Delta}_{t,k}^{\mathrm{HO}} := \frac{1}{N_{\mathrm{HO}}}\sum_{x \in H_r} d_k(x)$, keep-precision (fraction of committed steps with $\hat{\Delta}_{t,\hat{k}}^{\mathrm{HO}} > 0$), unconditional confirmation bias $\hat{\gB}_{\gM} = \frac{1}{T}\sum_{t=0}^{T-1}(\hat{S}_{\gM,t} - \hat{\Delta}_{\gM,t}^{\mathrm{HO}})$, and noise-corrected confirmation MSE $\widehat{\mathrm{MSE}}_{\gM} = \frac{1}{T}\sum_{t=0}^{T-1}[(\hat{S}_{\gM,t} - \hat{\Delta}_{\gM,t}^{\mathrm{HO}})^2 - \hat{v}_t^{\mathrm{HO}}]$, where $\hat{v}_t^{\mathrm{HO}} = \hat{s}_{\mathrm{HO},t}^2 / N_{\mathrm{HO}}$ subtracts finite-$N_{\mathrm{HO}}$ sampling variance (raw and noise-corrected MSE in Appendix~\ref{app:extended_experiments}). We compare eight rules at equal per-step validation cost ($K \times m$ executions per step): Base ($a_0$), Pooled Greedy ($\tau = 0$), Pooled Greedy (AIDE$^2$, $\tau = 1/m$) \citep{jiang2025aide,srikanth2026recursive}, Reusable Holdout ($\tau_{\mathrm{Lad}}$) \citep{dwork2015preserving,blum2015ladder}, Sequential Gate (\texttt{CS-Gate}) \citep{howard2021time,waudbysmith2024estimating}, Single-Split (50/50), \texttt{Double-CF} ($\tau = 0$), and our \texttt{Double-CF} Argmax and Consensus variants ($\tau = 1/m$). Reusable Holdout and \texttt{CS-Gate} subtract $\lambda_t \hat{\sigma}_k\sqrt{\ln K / m}$ from $\hat{S}_{\mathrm{G}}$ prior to gating.

\begin{figure}[t]
\figuretype
\centering
\includegraphics[width=\linewidth]{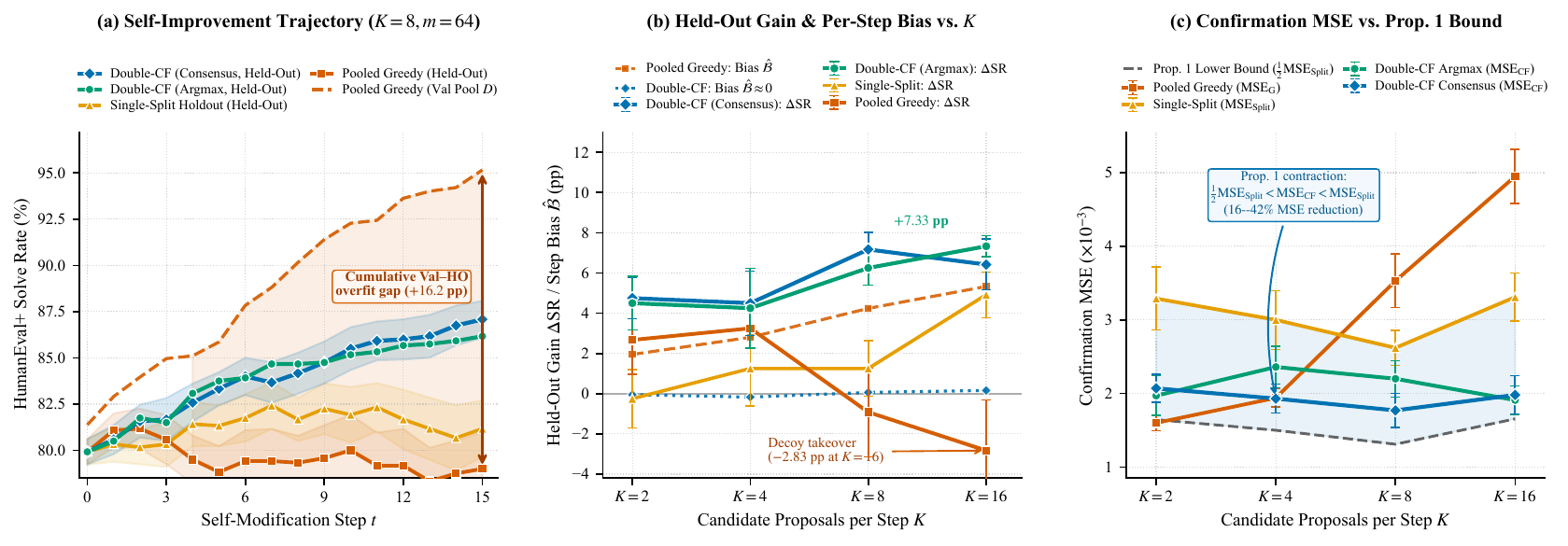}
\caption{\textbf{HumanEval+ trajectories and confirmation error.} Claude Sonnet 4, $m=64$, $N=12$ independent runs. \textbf{(a)} Validation vs.\ held-out solve rate across $T = 15$ steps ($K = 8$): pooled greedy inflates validation score to $95.2\%$ while held-out stalls at $79.00\%$ ($+16.2$~pp overfit gap); \texttt{Double-CF} reaches $87.08\%$ (Consensus) and $86.17\%$ (Argmax), beating Pooled Greedy ($+8.08$~pp, $p = 0.0005$) and Single-Split Holdout ($81.17\%$; $+5.92$~pp, $p = 0.0024$). \textbf{(b)} Cumulative 15-step held-out gain $\Delta\text{SR}$ and per-step bias $\hat{\gB}_{\mathrm{G}}$ across $K \in \{2, 4, 8, 16\}$: pooled greedy bias climbs from $+1.95$ to $+5.33$~pp while $\Delta\text{SR}$ drops from $+2.67$~pp ($K = 2$) to $-2.83$~pp ($K = 16$); \texttt{Double-CF} reaches $+6.42$~pp (Consensus) and $+7.33$~pp (Argmax) at $K = 16$ (vs.\ $+4.92$~pp for Single-Split). \textbf{(c)} Confirmation MSE stays inside $(\frac{1}{2}\mathrm{MSE}_{\mathrm{Split}}, \mathrm{MSE}_{\mathrm{Split}})$ across all $K$ ($16\text{--}42\%$ reduction; Proposition~\ref{prop:variance}).}
\label{fig:results}
\end{figure}

\paragraph{Eliminating Confirmation Bias and Isolating Cross-Fitting Gains (Table~\ref{tab:main}).}
Table~\ref{tab:main} and Figure~\ref{fig:results}(a) show that pooled greedy acceptance incurs $+3.90$ to $+4.37$~pp per-step confirmation bias across all four benchmark--backbone pairs. On HumanEval+ with Claude Sonnet 4, Pooled Greedy (AIDE$^2$) commits $8.42 \pm 2.02$ edits and inflates the validation score from $81.4\%$ to $95.2\%$, while held-out solve rate stalls at $79.00 \pm 6.95\%$ ($+16.2$~pp overfit gap; $44.7 \pm 16.7\%$ KP); Pooled Greedy ($\tau = 0.00$) commits $8.58 \pm 2.11$ times ($48.2\%$ KP) and reaches $81.08 \pm 6.43\%$. By contrast, \texttt{Double-CF} (Consensus) and \texttt{Double-CF} (Argmax) keep per-step bias within $[-0.54, +0.23]$~pp (Theorem~\ref{thm:unbiased}(i)), raise KP to $64.3\text{--}84.4\%$ and $67.9\text{--}81.1\%$, and beat Pooled Greedy (AIDE$^2$) on all four pairs: $+8.08$~pp on HE+/Claude ($95\%$ CI $[+4.22, +11.95]$, $p = 0.00049$), $+6.58$~pp on HE+/GPT-4o ($p = 0.0195$; Argmax $+8.33$~pp, $p = 0.0044$), $+8.18$~pp on Polyglot/Claude ($p = 0.0107$; Argmax $+6.88$~pp, $p = 0.0034$), and $+8.80$~pp on Polyglot/GPT-4o ($p = 0.0034$; Argmax $+7.66$~pp, $p = 0.0010$).

Comparing \texttt{Double-CF} directly against Single-Split Holdout ($\hat{\gB}_{\mathrm{Split}} \in [-0.10, +0.11]$~pp) isolates the benefit of cross-fitting. At $K = 8$, \texttt{Double-CF} (Consensus) cuts confirmation MSE by $27.8\text{--}50.6\%$, raises KP by $+16.2\text{--}38.7$~pp ($64.3\text{--}84.4\%$ vs.\ $45.7\text{--}58.0\%$), and improves held-out solve rate across all four pairs by $+4.83$~pp pooled over all $48$ paired runs ($t = 4.52$, $36/48$ positive; $+5.92$~pp on HE+/Claude, $p = 0.0024$; $+4.75$~pp on HE+/GPT-4o, $p = 0.0659$, Wilcoxon $p = 0.0391$; $+4.35$~pp on Polyglot/Claude; $+4.30$~pp on Polyglot/GPT-4o, $p = 0.0518$; Argmax $+4.43$~pp pooled, $t = 5.38$, $37/48$ positive; Table~\ref{tab:paired_tests}).

\paragraph{Scaling Candidate Fan-Out $K$ and Confirmation Variance (Table~\ref{tab:fanout}, Figure~\ref{fig:results}(b,c)).}
Table~\ref{tab:fanout}, Figure~\ref{fig:results}(b,c), and Table~\ref{tab:multi_ksweep} test Theorem~\ref{thm:drift} and Proposition~\ref{prop:variance} across $K \in \{2, 4, 8, 16\}$. On HE+/Claude (Table~\ref{tab:fanout}), raising $K$ under Pooled Greedy (AIDE$^2$) amplifies $\hat{\gB}_{\mathrm{G}}$ from $+1.95$ to $+5.33$~pp and drops $\Delta\text{SR}$ from $+2.67 \pm 5.91$~pp ($K = 2$) to $-2.83 \pm 8.71$~pp ($K = 16$, SR $77.08\%$), with similar decoy takeover at $K = 16$ on HE+/GPT-4o ($-2.67 \pm 7.68$~pp) and Polyglot/Claude ($-2.48 \pm 9.20$~pp). Under \texttt{Double-CF}, confirmation MSE closely tracks Proposition~\ref{prop:variance}'s theoretical ratio $\frac{1}{2}\bigl(1 + \frac{c_K^2}{K-1}\bigr) \in [0.604, 0.677]$ across independent trajectories (empirical $\mathrm{MSE}_{\mathrm{CF}}/\mathrm{MSE}_{\mathrm{Split}}$ mean $0.619$, range $0.451\text{--}0.840$ across all $32$ cells; Table~\ref{tab:multi_ksweep}), and at $K = 16$ cross-fitting sustains $+8.25\text{--}12.22$~pp held-out gains over Pooled Greedy ($p \le 0.0420$ across all four settings) and $+1.50\text{--}6.31$~pp over Single-Split Holdout.

\section{Discussion, Limitations, and Conclusion}
\label{sec:conclusion}

\paragraph{Limitations and Scope.}
The per-step guarantees require fresh evaluation data conditional on the proposed edits. Once a parent depends on earlier scores, a new partition of the same tasks need not satisfy Assumption~\ref{assump:iid}, even on the next step. The Gaussian comparisons isolate effects of selection and agreement. Shared task difficulty, ties and dependence across edits can change these effects. Consensus may miss beneficial edits when different candidates win the two halves.

\paragraph{Conclusion.}
With fresh i.i.d.\ tasks, cross-fitting gives an unbiased pre-gate score for the average gain of the two winners. In the Gaussian model, agreement reduces false commits under the global null but can suppress genuine improvements as the pool grows. In the reported comparisons, cross-fitting cuts confirmation MSE to a mean ratio of $0.62\times$ single-split holdout, and yields $+4.43\text{--}4.83$~pp pooled held-out gains over single-split ($+6.58\text{--}12.22$~pp over pooled greedy).

\bibliography{refs}
\bibliographystyle{iclr2027_conference}

\input{appendix}

\end{document}

%% file: math_commands.tex
\usepackage{amsmath,amsfonts,bm}

\def\1{\bm{1}}

\def\va{{\bm{a}}}
\def\vb{{\bm{b}}}

\DeclareMathAlphabet{\mathsfit}{\encodingdefault}{\sfdefault}{m}{sl}
\SetMathAlphabet{\mathsfit}{bold}{\encodingdefault}{\sfdefault}{bx}{n}

\def\gB{{\mathcal{B}}}

\def\gD{{\mathcal{D}}}

\def\gF{{\mathcal{F}}}

\def\gM{{\mathcal{M}}}
\def\gN{{\mathcal{N}}}

\def\gP{{\mathcal{P}}}

\def\gX{{\mathcal{X}}}

\def\sP{{\mathbb{P}}}

\newcommand{\E}{\mathbb{E}}

\newcommand{\R}{\mathbb{R}}

\newcommand{\Var}{\mathrm{Var}}

\newcommand{\Cov}{\mathrm{Cov}}

\DeclareMathOperator*{\argmax}{arg\,max}

%% file: appendix.tex
\appendix

\section{Notation Summary and Algorithmic Details}
\label{app:notation}

Table~\ref{tab:notation} summarizes the notation used throughout the main text and the mathematical proofs in Appendix~\ref{app:proofs}.

\begin{table}[ht!]
\caption{Summary of notation for iterative scaffold self-modification and cross-fitted confirmation.}
\label{tab:notation}
\vspace{1pt}
\centering
{\renewcommand{\arraystretch}{0.86}%
\resizebox{0.96\linewidth}{!}{%
\begin{tabular}{@{}ll@{}}
\toprule
\textbf{Symbol} & \textbf{Meaning} \\
\midrule
$\mathcal{X}, \mathcal{P}$ & Benchmark instance space and ground-truth task distribution over $\mathcal{X}$ \\
$a_t, a_{t,k}$ & Current parent agent scaffold at step $t$ and $k$-th candidate diff ($k \in [K] := \{1,\dots,K\}$) \\
$K \ge 2$ & Candidate fan-out (number of candidate scaffold diffs proposed at step $t$) \\
$D, D_A, D_B$ & Validation batch of even size $m \ge 2$, partitioned into disjoint halves $|D_A| = |D_B| = m/2$ \\
$\mathcal{F}_A, \mathcal{F}_B$ & Half-split $\sigma$-fields $\mathcal{F}_A := \sigma(\{(x, \{y(a_{t,k},x)\}_{k=0}^K) : x \in D_A\})$ and $\mathcal{F}_B$ analogously \\
$y(a, x) \in \{0, 1\}$ & Binary unit-test indicator ($1$ if agent $a$ passes task instance $x$, $0$ otherwise) \\
$d_k(x) \in \{-1, 0, +1\}$ & Paired per-instance pass-rate difference $y(a_{t,k}, x) - y(a_t, x)$ \\
$\Delta_k \in [-1, 1]$ & True expected held-out gain $\E_{x \sim \mathcal{P}}[d_k(x)]$ of candidate $k$ over $a_t$ \\
$\bm{\Delta} \in [-1, 1]^K$ & Vector of true candidate gains $(\Delta_1, \dots, \Delta_K)^\top$, with $\Delta_0^\star := \max_{k \in [K]} \Delta_k$ \\
$\hat{\Delta}_k^{(A)}, \hat{\Delta}_k^{(B)}$ & Half-split empirical gains $\frac{2}{m}\sum_{x \in D_A} d_k(x)$ and $\frac{2}{m}\sum_{x \in D_B} d_k(x)$ \\
$\hat{\Delta}_k$ & Pooled validation gain $\frac{1}{m}\sum_{x \in D} d_k(x) = \frac{1}{2}(\hat{\Delta}_k^{(A)} + \hat{\Delta}_k^{(B)})$ \\
$\xi_{h,k}, \xi_k$ & Half-split estimation error $\hat{\Delta}_k^{(h)} - \Delta_k$ ($h \in \{A, B\}$) and pooled error $\hat{\Delta}_k - \Delta_k$ \\
$\sigma^2, \sigma_H^2$ & Per-instance error variance $\Var(d_k(x))$ and half-split variance $\sigma_H^2 := 2\sigma^2/m$ \\
$k_{\mathrm{G}}^\star, k_A^\star, k_B^\star$ & Empirical maximizers on $D$, $D_A$, and $D_B$ (with uniform random tie-breaking) \\
$S_A, S_B$ & Swapped out-of-fold confirmation scores $S_A := \hat{\Delta}_{k_A^\star}^{(B)}$ and $S_B := \hat{\Delta}_{k_B^\star}^{(A)}$ \\
$\hat{\Delta}_{\mathrm{CF}}$ & Cross-fitted confirmation statistic $\frac{1}{2}(S_A + S_B) = \frac{1}{2}(\hat{\Delta}_{k_A^\star}^{(B)} + \hat{\Delta}_{k_B^\star}^{(A)})$ \\
$\tau \ge 0$ & Acceptance margin required to commit a modification over $a_t$ \\
$\mathcal{B}_{\mathcal{M}}(\bm{\Delta}; K, m)$ & Per-step confirmation bias $\E[\hat{S}_{\mathcal{M}} - \bar{\Delta}_{\mathcal{M}}]$ of acceptance mechanism $\mathcal{M}$ \\
$\mathrm{MSE}_{\mathcal{M}}(\bm{\Delta}; K, m)$ & Confirmation mean-squared error $\E[(\hat{S}_{\mathcal{M}} - \bar{\Delta}_{\mathcal{M}})^2]$ around target $\bar{\Delta}_{\mathcal{M}}$ \\
$\phi(\cdot), \Phi(\cdot)$ & Standard normal density $\frac{1}{\sqrt{2\pi}}e^{-z^2/2}$ and cumulative distribution function \\
$c_K$ & Expected maximum $\E[\max_{k \in [K]} Z_k]$ of $K$ i.i.d.\ $\mathcal{N}(0, 1)$ variables \\
\bottomrule
\end{tabular}%
}}
\end{table}

\paragraph{Tie-Breaking and Disjoint Partitioning Protocol.}
A half-sample mean lies on a grid with spacing $1/(m/2)=2/m$ because a paired gain may equal zero. We draw mutually independent uniform permutations for the two half-samples and the pooled selector, independent of all data. Each selector takes the first maximizer in its permutation. In proofs we augment the data fields in Table~\ref{tab:notation} by the corresponding permutation. Under an exchangeable score law this gives uniform winner probabilities. Equal means alone do not imply exchangeability. In the Gaussian model ties have probability zero and $\sigma^2$ is a scale parameter.

\begin{algorithm}[ht]
\caption{One Step of Cross-Fitted Double-Checked Acceptance (\texttt{Double-CF})}
\label{alg:dca}
\begin{algorithmic}[1]
\REQUIRE Parent agent scaffold $a_t$, candidate fan-out $K \ge 2$, validation batch $D$ of even size $m$, acceptance margin $\tau \ge 0$, mode $\texttt{rule} \in \{\texttt{Argmax}, \texttt{Consensus}\}$.
\STATE Propose $K$ candidate scaffold modifications $a_{t,1}, \dots, a_{t,K}$ from $a_t$, and evaluate $a_t$ and $\{a_{t,k}\}_{k=1}^K$ on $x \in D$ to obtain paired gains $d_k(x) = y(a_{t,k}, x) - y(a_t, x) \in \{-1, 0, +1\}$.
\STATE Partition $D$ uniformly at random into disjoint halves $D_A, D_B$ with $|D_A| = |D_B| = m/2$.
\STATE Compute half-split means $\hat{\Delta}_k^{(A)} \leftarrow \frac{2}{m}\sum_{x \in D_A} d_k(x)$ and $\hat{\Delta}_k^{(B)} \leftarrow \frac{2}{m}\sum_{x \in D_B} d_k(x)$ for each $k \in [K]$.
\STATE Select within-half winners $k_A^\star \leftarrow \argmax_{k \in [K]} \hat{\Delta}_k^{(A)}$ and $k_B^\star \leftarrow \argmax_{k \in [K]} \hat{\Delta}_k^{(B)}$.
\STATE Compute swapped out-of-fold confirmation scores $S_A \leftarrow \hat{\Delta}_{k_A^\star}^{(B)}$, $S_B \leftarrow \hat{\Delta}_{k_B^\star}^{(A)}$, and $\hat{\Delta}_{\mathrm{CF}} \leftarrow \frac{1}{2}(S_A + S_B)$.
\IF{$\texttt{rule} == \texttt{Consensus}$}
    \STATE \textbf{if} $k_A^\star = k_B^\star$ \textbf{and} $\hat{\Delta}_{\mathrm{CF}} \ge \tau$ \textbf{then return} $a_{t+1} \leftarrow a_{t,k_A^\star}$ \textbf{else return} $a_{t+1} \leftarrow a_t$.
\ELSE
    \STATE Set $k_{\mathrm{CF}}^\star \leftarrow k_A^\star$ if $S_A \ge S_B$ else $k_B^\star$; \textbf{if} $\hat{\Delta}_{\mathrm{CF}} \ge \tau$ \textbf{and} $\min(S_A, S_B) \ge 0$ \textbf{then return} $a_{t+1} \leftarrow a_{t,k_{\mathrm{CF}}^\star}$ \textbf{else return} $a_t$.
\ENDIF
\end{algorithmic}
\end{algorithm}

\section{Complete Proofs of Theoretical Results}
\label{app:proofs}

\subsection{Auxiliary Gaussian Tail Inequalities}

We first record two self-contained Gaussian tail bounds used in Theorem~\ref{thm:unbiased}.
\textbf{Gaussian Tail Lemma A (Cram\'er--Chernoff Upper Bound):} \emph{For $Z \sim \mathcal{N}(0, 1)$ and $t \ge 0$, $1 - \Phi(t) \le \frac{1}{2}e^{-t^2/2}$.}
\emph{Proof:} For $u \ge t \ge 0$, $u^2 - t^2 = (u - t)(u + t) \ge (u - t)^2$, so $e^{-u^2/2} \le e^{-t^2/2} e^{-(u-t)^2/2}$. Integrating from $t$ to $\infty$ with $v = u - t \ge 0$ gives $1 - \Phi(t) \le e^{-t^2/2}\frac{1}{\sqrt{2\pi}}\int_0^\infty e^{-v^2/2}\,dv = \frac{1}{2}e^{-t^2/2}$. $\square$

\textbf{Gaussian Tail Lemma B (Gordon--Birnbaum Mill's Ratio Lower Bound):} \emph{For $Z \sim \mathcal{N}(0, 1)$ and $a \ge 0$, $1 - \Phi(a) \ge \frac{a}{a^2 + 1}\phi(a)$.}
\emph{Proof:} Let $r(a) := (1 - \Phi(a)) - \frac{a}{a^2+1}\phi(a)$ for $a \ge 0$. Then $r(0) = \frac{1}{2} > 0$, $\lim_{a \to \infty} r(a) = 0$, and $r'(a) = -\phi(a) - \frac{(a^2+1) - 2a^2}{(a^2+1)^2}\phi(a) + \frac{a^2}{a^2+1}\phi(a) = -\frac{2}{(a^2+1)^2}\phi(a) < 0$ via $\phi'(a) = -a\phi(a)$, so $r(a) > 0$ for all $a \ge 0$. $\square$

\subsection{Proof of Lemma~\ref{lem:ibp} (Selection-Event Integration by Parts)}
\label{app:proof_lem1}

\emph{Proof.} Fix $h \in \{A, B\}$. Under Assumption~\ref{assump:gaussian}, $\bm{\xi}_h = (\xi_{h,1}, \dots, \xi_{h,K})^\top \sim \mathcal{N}(\mathbf{0}, \sigma_H^2 I_K)$ where $\sigma_H^2 = \frac{2\sigma^2}{m} > 0$. Because the joint law of $\bm{\xi}_h$ is absolutely continuous with respect to Lebesgue measure on $\R^K$, boundary ties $\{\hat{\Delta}_i^{(h)} = \hat{\Delta}_j^{(h)}\}$ for $i \neq j$ have probability zero, so up to a Lebesgue null set,
\[
\mathbb{I}\{k_h^\star = i\} = \prod_{l \neq i} \mathbb{I}\bigl\{\Delta_i + \xi_{h,i} > \Delta_l + \xi_{h,l}\bigr\} = \prod_{l \neq i} \mathbb{I}\bigl\{\xi_{h,i} - \xi_{h,l} > \Delta_l - \Delta_i\bigr\}.
\]

\paragraph{Part (i): Orthogonal sum-difference decomposition and zero row sums.}
Consider the total noise sum $S_{\mathrm{sum}} := \sum_{j=1}^K \xi_{h,j}$ and the $(K-1)$-dimensional vector of pairwise differences $\bm{D}_i := (\xi_{h,i} - \xi_{h,l})_{l \neq i}$. Since $(S_{\mathrm{sum}}, \bm{D}_i^\top)^\top$ is a linear transformation of the jointly Gaussian vector $\bm{\xi}_h$, it is jointly Gaussian. For every $l \neq i$, the covariance between $S_{\mathrm{sum}}$ and $D_{i,l} = \xi_{h,i} - \xi_{h,l}$ is
\[
\Cov(S_{\mathrm{sum}}, \xi_{h,i} - \xi_{h,l}) = \sum_{j=1}^K \Cov(\xi_{h,j}, \xi_{h,i}) - \sum_{j=1}^K \Cov(\xi_{h,j}, \xi_{h,l}) = \sigma_H^2 - \sigma_H^2 = 0.
\]
For jointly Gaussian random variables, zero covariance implies mutual independence, so $S_{\mathrm{sum}} \perp\!\!\!\perp \bm{D}_i$. Since $\mathbb{I}\{k_h^\star = i\}$ is a Borel function of $\bm{D}_i$ alone, $\mathbb{I}\{k_h^\star = i\} \perp\!\!\!\perp S_{\mathrm{sum}}$. Taking expectations and using linearity,
\[
\sum_{j=1}^K M_{i,j}(\bm{\Delta}) = \E\bigl[\mathbb{I}\{k_h^\star = i\}\, S_{\mathrm{sum}}\bigr] = \E\bigl[\mathbb{I}\{k_h^\star = i\}\bigr]\,\E[S_{\mathrm{sum}}] = p_{h,i}(\bm{\Delta}) \cdot 0 = 0.
\]

\paragraph{Part (ii): Off-diagonal boundary integral and symmetry.}
Fix $i \neq j$. Write $\xi_{h,k} = \sigma_H Z_k$ where $Z_1, \dots, Z_K \stackrel{\mathrm{i.i.d.}}{\sim} \mathcal{N}(0, 1)$, so $M_{i,j}(\bm{\Delta}) = \sigma_H \E[\mathbb{I}\{k_h^\star = i\}\, Z_j]$. Conditioning on $(Z_l)_{l \neq j}$, the indicator $\mathbb{I}\{k_h^\star = i\}$ factors into two parts:
\[
\mathbb{I}\{k_h^\star = i\} = E_{i,-j} \cdot \mathbb{I}\Bigl\{Z_j < Z_i + \frac{\Delta_i - \Delta_j}{\sigma_H}\Bigr\}, \qquad E_{i,-j} := \prod_{l \notin \{i, j\}} \mathbb{I}\Bigl\{Z_l < Z_i + \frac{\Delta_i - \Delta_l}{\sigma_H}\Bigr\},
\]
where $E_{i,-j}$ does not depend on $Z_j$. Since $\E[|Z_j|] = \sqrt{2/\pi} < \infty$, Fubini's theorem permits integrating over $Z_j$ first. Using the fundamental identity $\phi'(z) = -z\phi(z)$, for any real upper limit $b := Z_i + \frac{\Delta_i - \Delta_j}{\sigma_H}$,
\[
\int_{-\infty}^b z_j \phi(z_j)\,dz_j = \int_{-\infty}^b \bigl(-\phi'(z_j)\bigr)\,dz_j = -\bigl[\phi(z_j)\bigr]_{-\infty}^b = -\phi(b).
\]
Next, conditioned on $Z_i = z$, the remaining $K-2$ variables $(Z_l)_{l \notin \{i,j\}}$ are independent standard normals, so $\E[E_{i,-j} \mid Z_i = z] = \prod_{l \notin \{i,j\}} \Phi\bigl(z + \frac{\Delta_i - \Delta_l}{\sigma_H}\bigr)$. Integrating over $Z_i = z \sim \mathcal{N}(0, 1)$ gives
\[
M_{i,j}(\bm{\Delta}) = -\sigma_H \int_{-\infty}^{\infty} \phi(z)\,\phi\Bigl(z + \frac{\Delta_i - \Delta_j}{\sigma_H}\Bigr)\prod_{l \notin \{i, j\}} \Phi\Bigl(z + \frac{\Delta_i - \Delta_l}{\sigma_H}\Bigr)\,dz.
\]
Because $\phi(\cdot) > 0$ and $\Phi(\cdot) > 0$ everywhere on $\R$, the integrand is strictly positive on all of $\R$, which proves $M_{i,j}(\bm{\Delta}) < 0$ for all $i \neq j$. Making the affine change of variables $u = z + \frac{\Delta_i}{\sigma_H}$ (with $du = dz$) gives
\[
M_{i,j}(\bm{\Delta}) = -\sigma_H \int_{-\infty}^{\infty} \phi\Bigl(u - \frac{\Delta_i}{\sigma_H}\Bigr)\phi\Bigl(u - \frac{\Delta_j}{\sigma_H}\Bigr)\prod_{l \notin \{i, j\}} \Phi\Bigl(u - \frac{\Delta_l}{\sigma_H}\Bigr)\,du,
\]
which is invariant under swapping $i$ and $j$, proving $M_{i,j}(\bm{\Delta}) = M_{j,i}(\bm{\Delta})$. Completing the square in the product of the two Gaussian densities via $(z)^2 + (z + \delta_{ij})^2 = 2(z + \delta_{ij}/2)^2 + \delta_{ij}^2/2$ where $\delta_{ij} := \frac{\Delta_i - \Delta_j}{\sigma_H}$ yields $\phi(z)\phi(z+\delta_{ij}) = \frac{1}{\sqrt{2}}\phi(\frac{\Delta_i - \Delta_j}{\sqrt{2}\sigma_H})\,\sqrt{2}\phi(\sqrt{2}(z + \delta_{ij}/2))$. Substituting $w = \sqrt{2}(z + \delta_{ij}/2)$ (so $dw = \sqrt{2}\,dz$ and $z = \frac{w}{\sqrt{2}} - \frac{\Delta_i - \Delta_j}{2\sigma_H}$) establishes Equation~\eqref{eq:lemma1_offdiag}.

\paragraph{Part (iii): Diagonal positivity and homogeneous specialization.}
Combining Parts (i) and (ii) yields $M_{i,i}(\bm{\Delta}) = -\sum_{j \neq i} M_{i,j}(\bm{\Delta}) > 0$. Summing over $i \in [K]$ gives
\[
\sum_{i=1}^K M_{i,i}(\bm{\Delta}) = \E\Bigl[\sum_{i=1}^K \mathbb{I}\{k_h^\star = i\}\,\xi_{h,i}\Bigr] = \E\bigl[\xi_{h,k_h^\star}\bigr].
\]
For equal means, the winning noise is $\sigma_H\max_k Z_k$, so the trace is $\sigma_H c_K$. Exchangeability gives a common diagonal entry $\sigma_H c_K/K$ and a common off-diagonal entry. Zero row sums force the latter to equal $-\sigma_H c_K/[K(K-1)]$. $\square$

\paragraph{Geometric interpretation.}
Let $F(u)=\E[\max_i(u_i+\xi_{h,i})]$. Difference quotients in each coordinate are bounded by one, and the winner is unique almost surely, so dominated convergence gives $\partial_i F(u)=p_{h,i}(u)$. Integrate the indicator that coordinate $i$ wins against the density of $Y\sim\gN(u,\sigma_H^2 I_K)$. Differentiating this density in $u_j$ multiplies it by $(Y_j-u_j)/\sigma_H^2$. On compact sets of $u$ the differentiated integrand is bounded by $C(1+\|Y\|)\exp(-\|Y\|^2/(4\sigma_H^2))$ for a finite $C$. Thus
\[
 M(u)=\sigma_H^2\nabla^2 F(u),\qquad
 v^\top M(u)v=\sum_{i<j}(-M_{ij}(u))(v_i-v_j)^2.
\]
This weighted graph Laplacian has rank $K-1$ because all edge weights are positive.

\subsection{Proof of Theorem~\ref{thm:unbiased} (Unbiasedness vs.\ Winner's-Curse Inflation)}
\label{app:proof_thm1}

\emph{Proof.}

\paragraph{Part (i). Independent evaluation and pre-gate error.}
The two half-score vectors and their respective permutations form independent copies in either model. For each fixed $k$, $\E[\xi_{h,k}]=0$ by linearity for the i.i.d.\ sample and by construction in the Gaussian model. We include the tie-breaking permutation in $\gF_h$ throughout.

For $S_A = \hat{\Delta}_{k_A^\star}^{(B)}$, the selected index $k_A^\star$ is $\mathcal{F}_A$-measurable, so for each $k \in [K]$ the indicator $\mathbb{I}\{k_A^\star = k\}$ is $\mathcal{F}_A$-measurable, whereas $\hat{\Delta}_k^{(B)} = \Delta_k + \xi_{B,k}$ is $\mathcal{F}_B$-measurable and therefore independent of $\mathcal{F}_A$. Using linearity and pulling out known $\mathcal{F}_A$-measurable factors,
\[
\E[S_A \mid \mathcal{F}_A] = \sum_{k=1}^K \mathbb{I}\{k_A^\star = k\}\,\E\bigl[\hat{\Delta}_k^{(B)} \,\big|\, \mathcal{F}_A\bigr] = \sum_{k=1}^K \mathbb{I}\{k_A^\star = k\}\,\Delta_k = \Delta_{k_A^\star}.
\]
By symmetry of the two halves, $\E[S_B \mid \mathcal{F}_B] = \Delta_{k_B^\star}$ a.s. Taking unconditional expectations via the tower property gives $\mathcal{B}_{\mathrm{Split}}(\bm{\Delta}; K, m) = \E[\E[S_A - \Delta_{k_A^\star} \mid \mathcal{F}_A]] = 0$ and
\[
\mathcal{B}_{\mathrm{CF}}(\bm{\Delta}; K, m) = \frac{1}{2}\E\bigl[\E[S_A - \Delta_{k_A^\star} \mid \mathcal{F}_A]\bigr] + \frac{1}{2}\E\bigl[\E[S_B - \Delta_{k_B^\star} \mid \mathcal{F}_B]\bigr] = 0.
\]
By symmetry $\E[U_A^2]=\E[U_B^2]=\mathrm{MSE}_{\mathrm{Split}}$. The CF error is $(U_A+U_B)/2$, so
\[
 \E\left[\left(\frac{U_A+U_B}{2}\right)^2\right]
 =\frac12\E[U_A^2+U_B^2]-\frac14\E[(U_A-U_B)^2].
\]
This proves~\eqref{eq:thm1_unbiased}, with strict reduction exactly when $\sP(U_A\ne U_B)>0$. The two MSEs use their respective targets from Definition~\ref{def:metrics}.

\paragraph{Proof of Part (ii) (Winner's-curse inflation of Pooled Greedy Acceptance).}
Under Assumption~\ref{assump:gaussian}, the pooled error vector $\bm{\xi} = \frac{1}{2}(\bm{\xi}_A + \bm{\xi}_B)$ satisfies $\bm{\xi} \sim \mathcal{N}(\mathbf{0}, \frac{\sigma^2}{m} I_K)$. Applying Lemma~\ref{lem:ibp}(ii)--(iii) directly to the pooled sample of size $m$ (replacing the half-split standard deviation $\sigma_H = \sqrt{2}\sigma/\sqrt{m}$ by the pooled standard deviation $\sigma/\sqrt{m}$) gives
\begin{align*}
\mathcal{B}_{\mathrm{G}}(\bm{\Delta}; K, m) &= \E\bigl[\hat{\Delta}_{k_{\mathrm{G}}^\star} - \Delta_{k_{\mathrm{G}}^\star}\bigr] = \sum_{i=1}^K \E\bigl[\mathbb{I}\{k_{\mathrm{G}}^\star = i\}\,\xi_i\bigr] \\
&= \frac{\sigma}{\sqrt{2m}}\sum_{i=1}^K \sum_{j \neq i} \phi(\tilde{\delta}_{ij}) \int_{-\infty}^{\infty} \phi(w)\prod_{l \notin \{i, j\}} \Phi\Bigl(\frac{w}{\sqrt{2}} + \tilde{\gamma}_{ijl}\Bigr) dw > 0,
\end{align*}
where $\tilde{\delta}_{ij} := \frac{\sqrt{m}(\Delta_i - \Delta_j)}{\sqrt{2}\sigma}$ and $\tilde{\gamma}_{ijl} := \frac{\sqrt{m}(\Delta_i + \Delta_j - 2\Delta_l)}{2\sigma}$. When $\bm{\Delta} = \Delta_0^\star \mathbf{1}_K$, Lemma~\ref{lem:ibp}(iii) yields $\mathcal{B}_{\mathrm{G}}(\Delta_0^\star \mathbf{1}_K; K, m) = \frac{\sigma}{\sqrt{m}} c_K$.

To prove the upper bound on $c_K$, for any threshold $a \ge 0$, the pointwise bound $M_K := \max_{k \in [K]} Z_k \le a + \sum_{k=1}^K (Z_k - a)_+$ and integration by parts ($\E[(Z_1 - a)_+] = \phi(a) - a(1 - \Phi(a))$) combined with Gaussian Tail Lemma B yield
\[
c_K \le a + K\bigl(\phi(a) - a(1 - \Phi(a))\bigr) \le a + K\phi(a)\left(1 - \frac{a^2}{a^2+1}\right) = a + \frac{K\phi(a)}{a^2+1}.
\]
Setting $a = a_K := \sqrt{2\ln(K/2)} \ge 0$ for $K \ge 2$ gives $K\phi(a_K) = \sqrt{2/\pi}$ and $a_K^2 + 1 = 2\ln(K/2) + 1$, proving $c_K \le \sqrt{2\ln(K/2)} + \frac{\sqrt{2/\pi}}{2\ln(K/2)+1}$. Writing $x := 2\ln(K/2) \ge 0$, we have $\sqrt{2\ln K} - \sqrt{2\ln(K/2)} = \frac{2\ln 2}{\sqrt{x + 2\ln 2} + \sqrt{x}}$. For $x = 0$ ($K = 2$), $\sqrt{2/\pi} < 1 < \sqrt{2\ln 2}$. For $K \ge 3$, $x \ge 2\ln(3/2) > \frac{4}{5}$, and by AM--GM $\sqrt{x + 2\ln 2} + \sqrt{x} < 2\sqrt{x+1} \le x + 2$; since $\sqrt{2/\pi} < \frac{4}{5}$ and $2\ln 2 > \frac{4}{3}$, we have $\sqrt{2/\pi}(x+2) < \frac{4}{3}(x+1) < 2\ln 2\,(x+1)$, so $\frac{\sqrt{2/\pi}}{x+1} < \frac{2\ln 2}{x+2} \le \frac{2\ln 2}{\sqrt{x+2\ln 2}+\sqrt{x}}$, establishing $c_K < \sqrt{2\ln K}$ for all $K \ge 2$.

To prove the lower bound $c_K \ge \frac{1}{3}\sqrt{\ln K}$, the layer-cake identity gives $c_K = \int_0^\infty h_K(x)\,dx$ where $h_K(x) := 1 - \Phi(x)^K - (1 - \Phi(x))^K$ is strictly decreasing and nonnegative on $[0, \infty)$. Thus $c_K \ge t_K h_K(t_K)$ for any $t_K > 0$. For $K \in \{2, \dots, 7\}$, $\ln K < 2$ (as $e^2 > (8/3)^2 = 64/9 > 7$), and monotonicity of $c_K$ gives $c_K \ge c_2 = \frac{1}{\sqrt{\pi}} > \sqrt{\frac{7}{22}} > \frac{\sqrt{2}}{3} > \frac{1}{3}\sqrt{\ln K}$. For $K \ge 8$, choose $t_K = \sqrt{\ln K} \ge \sqrt{\ln 8} > 1$. Writing $s=\ln K$, Gaussian Tail Lemma B gives
\[
 K(1-\Phi(t_K))\ge \frac{e^{s/2}\sqrt{s}}{\sqrt{2\pi}(1+s)}.
\]
The logarithmic derivative of this lower bound is $(s^2+1)/(2s(1+s))>0$. At $s=\ln 8$ the bound exceeds $1/2$ (use that $\sqrt{s}/(1+s)$ decreases for $s>1$, $2<\ln8<2.1$ and $\pi<22/7$). Hence $\Phi(t_K)^K\le e^{-1/2}< 8/13$ by the exponential series. Also $(1-\Phi(t_K))^K\le 2^{-8}$. Thus $h_K(t_K)>1-8/13-2^{-8}>1/3$, proving the claimed lower bound.

\paragraph{Proof of Part (iii) (Null false-commit rate separation).}
Work in the Gaussian model with fixed noise scale, writing each score as its mean plus the same noise across comparisons. For any $\bm{\Delta} \in (-\infty, 0]^K$, we have $\hat{\Delta}_k(\bm{\Delta}) \le \hat{\Delta}_k(\mathbf{0})$ pointwise on every sample path for Pooled Greedy. For Single-Split Holdout, conditioning on $\mathcal{F}_A$ gives $\sP_{\bm{\Delta}}(S_A \ge \tau \mid \mathcal{F}_A) = 1 - \Phi\bigl(\frac{\sqrt{m}(\tau - \Delta_{k_A^\star})}{\sqrt{2}\sigma}\bigr) \le 1 - \Phi\bigl(\frac{\sqrt{m}\tau}{\sqrt{2}\sigma}\bigr) = \sP_{\mathbf{0}}(k_{\mathrm{Split}} \neq 0)$ since $\Delta_{k_A^\star} \le 0$.

Under the global Gaussian null, Greedy abstains exactly when every pooled noise is below $\tau$. Independence gives abstention probability $\Phi(\sqrt m\tau/\sigma)^K$. Split compares an independent $\gN(0,\sigma_H^2)$ score with $\tau$. This proves~\eqref{eq:thm1_fcr}.
For Consensus, exchangeability of each half's scores and uniform tie breaking make each index equally likely to win. Independent halves therefore agree with probability $1/K$. This argument also covers discrete exchangeable scores.
In the Gaussian model, symmetry makes the index independent of the maximum within each half. Let $M_K$ and $M_K'$ be independent maxima of $K$ standard normals each. Given agreement, the two scores have the joint law of $(\sigma_H M_K,\sigma_H M_K')$. Thus
\[
 \sP_{\mathbf0}(k_{\mathrm{CF}\text{-}\mathrm{cons}}\ne0)
 =\frac1K\sP\left(\frac{\sigma_H}{2}(M_K+M_K')\ge\tau\right)\le\frac1K.
\]
In particular, $\E[\hat\Delta_{\mathrm{CF}}\mid k_A^\star=k_B^\star]=\sigma_H c_K>0$ despite zero true gains. Further conditioning on the threshold leaves a strictly positive mean for $\tau\ge0$.

\paragraph{Why the homogeneous bound is not uniform.}
For independent halves with common winner probabilities $p_i$, agreement occurs with probability $\sum_i p_i^2=1/K+\sum_i(p_i-1/K)^2$. Fix $K>2$, $\tau=0$, and gains $(0,-L,\ldots,-L)$ with $0<L<1$. As $m$ grows, both halves select candidate 1 with probability tending to one. The Consensus decision differs from thresholding the pooled score of candidate 1 only if at least one selector misses it. Its false-commit probability therefore tends to $1/2>1/K$, exceeding the global-null bound for sufficiently large finite $m$. $\square$

\subsection{Proof of Theorem~\ref{thm:drift} (Expected Held-Out Drift and Keep-Precision Separation)}
\label{app:proof_thm2}

\emph{Proof.} Under Assumption~\ref{assump:planted}, $\Delta_1 = \Delta_+ > \tau \ge 0$ and $\Delta_2 = \dots = \Delta_K = -\eta < 0$. Any acceptance rule commits candidate $1$ with probability $q_{\mathcal{M},\mathrm{sig}}(K)$ (contributing $+\Delta_+$), commits one of the $K-1$ decoys with total probability $q_{\mathcal{M},\mathrm{dec}}(K)$ (contributing $-\eta$), or reverts to $a_t$ (contributing $0$). This immediately gives $\mathcal{D}_{\mathcal{M}}(K) = \Delta_+ q_{\mathcal{M},\mathrm{sig}}(K) - \eta q_{\mathcal{M},\mathrm{dec}}(K)$ and $\mathcal{P}_{\mathcal{M}}(K) = \frac{q_{\mathcal{M},\mathrm{sig}}(K)}{q_{\mathcal{M},\mathrm{sig}}(K) + q_{\mathcal{M},\mathrm{dec}}(K)}$.

\paragraph{Part (i): Exact Pooled Greedy integrals and large-$K$ decoy takeover.} For Parts (i)--(iii) we work in the Gaussian score model.
Let $\sigma_P := \sigma/\sqrt{m}$, so $\hat{\Delta}_1 = \Delta_+ + \sigma_P Z_1$ and $\hat{\Delta}_j = -\eta + \sigma_P Z_j$ for $j \ge 2$ with $Z_1, \dots, Z_K \stackrel{\mathrm{i.i.d.}}{\sim} \mathcal{N}(0, 1)$. Candidate $1$ is committed by Pooled Greedy iff $\hat{\Delta}_1 \ge \tau$ (i.e., $Z_1 \ge \frac{\tau - \Delta_+}{\sigma_P}$) and $\hat{\Delta}_j < \hat{\Delta}_1$ for all $j \ge 2$ (i.e., $\max_{2 \le j \le K} Z_j < Z_1 + \frac{\Delta_+ + \eta}{\sigma_P}$). Integrating over $Z_1 = z$ yields the exact expression for $q_{\mathrm{G},\mathrm{sig}}(K)$ in Equation~\eqref{eq:q_g_sig}. Similarly, a decoy is committed iff $M_{\mathrm{dec}} := \max_{2 \le j \le K} Z_j \ge \frac{\tau + \eta}{\sigma_P}$ and $Z_1 < M_{\mathrm{dec}} - \frac{\Delta_+ + \eta}{\sigma_P}$; since $M_{\mathrm{dec}}$ has density $(K-1)\phi(z)\Phi(z)^{K-2}$, integrating over $M_{\mathrm{dec}} = z$ yields Equation~\eqref{eq:q_g_dec}.

As $K \to \infty$, for every fixed $z \in \R$, $\Phi\bigl(z + \frac{\Delta_+ + \eta}{\sigma_P}\bigr) \in (0, 1)$, so $\Phi\bigl(z + \frac{\Delta_+ + \eta}{\sigma_P}\bigr)^{K-1} \to 0$ pointwise. Because the integrand of $q_{\mathrm{G},\mathrm{sig}}(K)$ is bounded by $\phi(z) \in L^1(\R)$, the Dominated Convergence Theorem gives $\lim_{K \to \infty} q_{\mathrm{G},\mathrm{sig}}(K) = 0$. For $q_{\mathrm{G},\mathrm{dec}}(K)$, for any fixed threshold $B > \frac{\tau + \eta}{\sigma_P}$, on the event $\{M_{\mathrm{dec}} \ge B\}$ we have $M_{\mathrm{dec}} \ge \frac{\tau + \eta}{\sigma_P}$, so
\[
1 \ge q_{\mathrm{G},\mathrm{dec}}(K) \ge \sP\Bigl(M_{\mathrm{dec}} \ge B,\; Z_1 < B - \frac{\Delta_+ + \eta}{\sigma_P}\Bigr) = \bigl(1 - \Phi(B)^{K-1}\bigr)\Phi\Bigl(B - \frac{\Delta_+ + \eta}{\sigma_P}\Bigr).
\]
Taking $\liminf_{K \to \infty}$ gives $\liminf_{K \to \infty} q_{\mathrm{G},\mathrm{dec}}(K) \ge \Phi\bigl(B - \frac{\Delta_+ + \eta}{\sigma_P}\bigr)$ for every $B$, and letting $B \to \infty$ proves $\lim_{K \to \infty} q_{\mathrm{G},\mathrm{dec}}(K) = 1$, hence $\lim_{K \to \infty} \mathcal{D}_{\mathrm{G}}(K) = -\eta$ and $\lim_{K \to \infty} \mathcal{P}_{\mathrm{G}}(K) = 0$.

\paragraph{Part (ii): Exact Single-Split Holdout factorization.}
Under Single-Split Holdout, candidate $1$ is selected on half $D_A$ with probability $p_{A,1}(K) = \int_{-\infty}^{\infty} \phi(z)\Phi\bigl(z + \frac{\Delta_+ + \eta}{\sigma_H}\bigr)^{K-1}\,dz$. Conditioned on $\{k_A^\star = 1\}$, $S_A = \Delta_+ + \xi_{B,1} \sim \mathcal{N}(\Delta_+, \sigma_H^2)$ is independent of $\mathcal{F}_A$, so $\sP(S_A \ge \tau \mid k_A^\star = 1) = \Phi\bigl(\frac{\Delta_+ - \tau}{\sigma_H}\bigr) = \alpha_{\mathrm{sig}} > \frac{1}{2}$. Conditioned on $\{k_A^\star = j\}$ for any decoy $j \ge 2$, $S_A = -\eta + \xi_{B,j} \sim \mathcal{N}(-\eta, \sigma_H^2)$, so $\sP(S_A \ge \tau \mid k_A^\star = j) = \Phi\bigl(-\frac{\eta + \tau}{\sigma_H}\bigr) = \beta_{\mathrm{dec}} < \frac{1}{2}$. Multiplying selection and confirmation probabilities gives $q_{\mathrm{Split},\mathrm{sig}}(K) = p_{A,1}(K)\alpha_{\mathrm{sig}}$ and $q_{\mathrm{Split},\mathrm{dec}}(K) = (1 - p_{A,1}(K))\beta_{\mathrm{dec}}$. Since $\lim_{K \to \infty} p_{A,1}(K) = 0$ by the Dominated Convergence Theorem, $\lim_{K \to \infty} \mathcal{D}_{\mathrm{Split}}(K) = -\eta\beta_{\mathrm{dec}} > -\frac{\eta}{2} > -\eta$.

\paragraph{Part (iii): Consensus Double-Checked protection.}
Under \texttt{Double-CF-cons}, committing a decoy requires both halves to select the exact same decoy $j \in \{2, \dots, K\}$. By exchangeability of the $K-1$ decoys within each half, $\sP(k_A^\star = j) = \sP(k_B^\star = j) = \frac{1 - p_{A,1}(K)}{K-1}$ for each $j \ge 2$. By independence of $\mathcal{F}_A$ and $\mathcal{F}_B$,
\[
q_{\mathrm{CF\text{-}cons},\mathrm{dec}}(K) \le \sum_{j=2}^K \sP(k_A^\star = j, k_B^\star = j) = \frac{(1 - p_{A,1}(K))^2}{K-1} \le \frac{1}{K-1} \to 0.
\]
Since $q_{\mathrm{CF\text{-}cons},\mathrm{sig}}(K) \le p_{A,1}(K)^2 \to 0$ as $K \to \infty$, we obtain $\lim_{K \to \infty} \mathcal{D}_{\mathrm{CF\text{-}cons}}(K) = 0$. Because $0 > -\eta\beta_{\mathrm{dec}} > -\eta$, there exists a finite threshold $K_0$ such that $\mathcal{D}_{\mathrm{CF\text{-}cons}}(K) > \mathcal{D}_{\mathrm{Split}}(K) > \mathcal{D}_{\mathrm{G}}(K)$ for all $K \ge K_0$. 
\paragraph{Keep-precision in the same limit.}
For Split the numerator tends to zero and the decoy probability tends to $\beta_{\mathrm{dec}}>0$. For Consensus both probabilities vanish, so we compare their rates. Standardize each half-score by adding $\eta$ and dividing by $\sigma_H$. Only coordinate 1 has nonzero mean, $d=(\Delta_++\eta)/\sigma_H$. Under the reference law of $K$ independent standard normals $Z_i$, let $W$ denote the event that coordinate 1 wins. The likelihood ratio of the shifted law is $L=\exp(dZ_1-d^2/2)$. Since $\sP_0(W)=1/K$ and $\E_0[L^3]=e^{3d^2}$, H\"older's inequality yields
\[
 p_{A,1}(K)=\E_0[L\mathbf1_W]\le e^{d^2}K^{-2/3},\qquad
 q_{\mathrm{CF}\text{-}\mathrm{cons},\mathrm{sig}}\le e^{2d^2}K^{-4/3}.
\]
Let $r_K$ be the probability that a decoy wins one half with score at least $\tau$. Then $r_K\to1$ since the maximum decoy score diverges in probability and $p_{A,1}\to0$. Each decoy accounts for $r_K/(K-1)$ by symmetry. Winning both halves above threshold suffices for a commit, hence
\[
 \frac{r_K^2}{K-1}\le q_{\mathrm{CF}\text{-}\mathrm{cons},\mathrm{dec}}
 \le\frac{1}{K-1}.
\]
The signal-to-decoy commit ratio tends to zero. Thus all three keep-precisions tend to zero even though the limiting drifts differ.

\paragraph{Part (iv). A finite-pool sufficient condition.}
In either model let $B_h$ denote a signal win on half $h$ with score at least $\tau$. Independence gives $\sP(B_A\cap B_B)=b^2$, a lower bound on the signal commit probability. A decoy commit requires $B_A^c\cap B_B^c$, of probability $(1-b)^2$. Substitution proves the drift bound. Taking nonnegative square roots gives the stated positivity condition.

For the paired binary model this condition can be checked using a population lower bound. Put $n=m/2$. Each $d_1$ lies in $[-1,1]$, as does $d_1-d_j=y(a_{t,1},x)-y(a_{t,j},x)$ because the parent cancels. A missed signal event requires a below-threshold signal score or some decoy tying or beating it. Hoeffding's inequality for the $n$ independent tasks and a union bound yield
\[
 b\ge\max\left\{0,1-e^{-n(\Delta_+-\tau)^2/2}
 -(K-1)e^{-n(\Delta_++\eta)^2/2}\right\}.
\]
This bound allows dependence across candidates. It may be vacuous for small samples or small gaps. $\square$

\subsection{Proof of Proposition~\ref{prop:variance} (Strict Variance Reduction from Cross-Fitting)}
\label{app:proof_prop1}

\emph{Proof.}

\paragraph{Part (i): Single-Split confirmation MSE.}
Conditioned on $\mathcal{F}_A$, $S_A - \Delta_{k_A^\star} = \xi_{B,k_A^\star} \sim \mathcal{N}(0, \sigma_H^2)$ where $\sigma_H^2 = \frac{2\sigma^2}{m}$. Taking expectations gives $\mathrm{MSE}_{\mathrm{Split}}(\bm{\Delta}; K, m) = \E[\E[\xi_{B,k_A^\star}^2 \mid \mathcal{F}_A]] = \frac{2\sigma^2}{m}$.

\paragraph{Part (ii): Exact Cross-Fitted confirmation MSE and strict inequality.}
Write $U_A := S_A - \Delta_{k_A^\star} = \xi_{B,k_A^\star}$ and $U_B := S_B - \Delta_{k_B^\star} = \xi_{A,k_B^\star}$, so that $\hat{\Delta}_{\mathrm{CF}} - \bar{\Delta}_{\mathrm{CF}} = \frac{1}{2}(U_A + U_B)$. By Part (i), $\E[U_A^2] = \E[U_B^2] = \frac{2\sigma^2}{m}$, so
\[
\mathrm{MSE}_{\mathrm{CF}}(\bm{\Delta}; K, m) = \frac{1}{4}\bigl(\E[U_A^2] + \E[U_B^2] + 2\E[U_A U_B]\bigr) = \frac{\sigma^2}{m} + \frac{1}{2}\E[U_A U_B].
\]
Expanding $U_A = \sum_{i=1}^K \mathbb{I}\{k_A^\star = i\}\xi_{B,i}$ and $U_B = \sum_{j=1}^K \mathbb{I}\{k_B^\star = j\}\xi_{A,j}$ and using the independence of $\mathcal{F}_A$ and $\mathcal{F}_B$,
\[
\E[U_A U_B] = \sum_{i,j=1}^K \E\bigl[\mathbb{I}\{k_A^\star = i\}\xi_{A,j}\bigr]\,\E\bigl[\mathbb{I}\{k_B^\star = j\}\xi_{B,i}\bigr] = \sum_{i,j=1}^K M_{i,j}(\bm{\Delta}) M_{j,i}(\bm{\Delta}) = \|M(\bm{\Delta})\|_F^2,
\]
where the last step uses $M_{j,i}(\bm{\Delta}) = M_{i,j}(\bm{\Delta})$ from Lemma~\ref{lem:ibp}(ii). Since $M_{i,j}(\bm{\Delta}) \neq 0$ for all $i, j$, $\|M(\bm{\Delta})\|_F^2 > 0$.

To prove the strict upper bound $\|M(\bm{\Delta})\|_F^2 < \frac{2\sigma^2}{m}$, apply the Cauchy--Schwarz inequality to the random variables $U_A$ and $U_B$:
\[
\|M(\bm{\Delta})\|_F^2 = \E[U_A U_B] \le \sqrt{\E[U_A^2]\,\E[U_B^2]} = \sqrt{\sigma_H^2 \cdot \sigma_H^2} = \sigma_H^2 = \frac{2\sigma^2}{m}.
\]
Equality in Cauchy--Schwarz holds if and only if there exists a deterministic constant $c \in \R$ such that $U_A = c\,U_B$ almost surely. However, conditioned on $\mathcal{F}_A$, the random variable $U_B = \sum_{j=1}^K \mathbb{I}\{k_B^\star = j\}\xi_{A,j}$ is supported on the finite set $\{\xi_{A,1}, \dots, \xi_{A,K}\}$ of cardinality at most $K$, whereas $U_A = \xi_{B,k_A^\star}$ has the continuous non-degenerate Gaussian law $\mathcal{N}(0, \sigma_H^2)$ with $\sigma_H^2 > 0$. Because a continuous Gaussian random variable assigns probability zero to every finite set, $\sP(U_A = c\,U_B \mid \mathcal{F}_A) = 0$ almost surely for every $c \in \R$, and taking expectations yields $\sP(U_A = c\,U_B) = 0$. Thus strict inequality holds in Cauchy--Schwarz, giving $0 < \|M(\bm{\Delta})\|_F^2 < \frac{2\sigma^2}{m}$. Substituting this into $\mathrm{MSE}_{\mathrm{CF}}(\bm{\Delta}; K, m) = \frac{\sigma^2}{m} + \frac{1}{2}\|M(\bm{\Delta})\|_F^2$ yields
\[
\frac{\sigma^2}{m} < \mathrm{MSE}_{\mathrm{CF}}(\bm{\Delta}; K, m) < \frac{2\sigma^2}{m} = \mathrm{MSE}_{\mathrm{Split}}(\bm{\Delta}; K, m).
\]

\paragraph{Part (iii): Homogeneous closed form and high-signal certification gain.}
When $\bm{\Delta} = \delta\mathbf{1}_K$, Lemma~\ref{lem:ibp}(iii) gives $M_{i,i} = \frac{\sigma_H c_K}{K}$ ($K$ diagonal entries) and $M_{i,j} = -\frac{\sigma_H c_K}{K(K-1)}$ ($K(K-1)$ off-diagonal entries). Summing their squares yields
\[
\|M(\delta\mathbf{1}_K)\|_F^2 = K\frac{\sigma_H^2 c_K^2}{K^2} + \frac{\sigma_H^2 c_K^2}{K(K-1)} = \frac{\sigma_H^2 c_K^2}{K-1} = \frac{2\sigma^2 c_K^2}{m(K-1)},
\]
which gives $\mathrm{MSE}_{\mathrm{CF}}(\delta\mathbf{1}_K; K, m) = \frac{\sigma^2}{m}\bigl(1 + \frac{c_K^2}{K-1}\bigr)$. Since $c_K < \sqrt{2\ln K}$ by Theorem~\ref{thm:unbiased}(ii), $\frac{c_K^2}{K-1} < \frac{2\ln K}{K-1} \to 0$ as $K \to \infty$.

For the dominant-signal limit in the Gaussian model, fix $K,m,\sigma,\tau$ and $\Delta_1>\tau$. Write $E_1=\{k_A^\star=k_B^\star=1\}$. A union bound gives
\[
 \sP(E_1^c)\le 2\sum_{j=2}^K\Phi\left(\frac{\Delta_j-\Delta_1}{\sqrt2\sigma_H}\right)\longrightarrow0.
\]
On $E_1$, Consensus agrees with thresholding $\hat\Delta_1$ and Split agrees with thresholding $\hat\Delta_1^{(B)}$. Thus each commit probability differs from the corresponding unconditional threshold probability by at most $\sP(E_1^c)$. The unconditional standard deviations are $\sigma/\sqrt m$ and $\sigma_H$, respectively. This proves the two limits without assigning a Gaussian law conditional on selection. The unbounded separation is a Gaussian model limit only. $\square$

\section{Extended Experimental Analyses}
\label{app:extended_experiments}

\paragraph{Numerical Evaluation of Gaussian Order-Statistic Constants and Cross-Fitted MSE Ratios.}
In Proposition~\ref{prop:variance}(iii), the confirmation MSE of \texttt{Double-CF} on a homogeneous pool $\bm{\Delta} = \delta\mathbf{1}_K$ is given by $\mathrm{MSE}_{\mathrm{CF}}(\delta\mathbf{1}_K; K, m) = \frac{\sigma^2}{m}\bigl(1 + \frac{c_K^2}{K-1}\bigr)$, whereas Single-Split Holdout has $\mathrm{MSE}_{\mathrm{Split}}(\bm{\Delta}; K, m) = \frac{2\sigma^2}{m}$ for all $\bm{\Delta}$. For $K \in \{2, 4, 8, 16\}$, the exact expected maxima $c_K = \E[\max_{k \in [K]} Z_k]$ of $K$ i.i.d.\ standard normal variables are $c_2 = \frac{1}{\sqrt{\pi}} \approx 0.5642$, $c_4 \approx 1.0294$, $c_8 \approx 1.4236$, and $c_{16} \approx 1.7660$. Consequently, the cross-selection covariance ratio $\frac{c_K^2}{K-1}$ takes the values $0.3183$ ($K=2$), $0.3532$ ($K=4$), $0.2895$ ($K=8$), and $0.2079$ ($K=16$). Notice that $\frac{c_K^2}{K-1}$ is largest at $K=4$ among these four choices and tends to zero at rate $O(\frac{\ln K}{K})$. Relative to $\mathrm{MSE}_{\mathrm{Split}} = \frac{2\sigma^2}{m}$, the theoretical homogeneous MSE ratio $\mathrm{MSE}_{\mathrm{CF}} / \mathrm{MSE}_{\mathrm{Split}} = \frac{1}{2}\bigl(1 + \frac{c_K^2}{K-1}\bigr)$ equals $0.659$ ($K=2$), $0.677$ ($K=4$), $0.645$ ($K=8$), and $0.604$ ($K=16$), strictly bounded inside $(0.5, 1.0)$ for every finite $K$ and closely matching the empirical MSE ratios across independent trajectories in Tables~\ref{tab:fanout} and~\ref{tab:multi_ksweep} (mean empirical ratio $0.619$, range $[0.451, 0.840]$ across all $32$ $(K, \text{setting}, \text{variant})$ cells).

\paragraph{Operational Definition of Held-Out Target Gains, Confirmation Bias, Noise-Corrected MSE, and Trajectory Overfitting.}
Because true population gains $\Delta_k$ are unobserved on finite benchmarks, we evaluate each candidate's out-of-sample gain on the disjoint held-out task set $H_r$ ($N_{\mathrm{HO}} = 100$ on HumanEval+, $161$ on Polyglot): $\hat{\Delta}_{t,k}^{\mathrm{HO}} := \frac{1}{N_{\mathrm{HO}}}\sum_{x \in H_r} d_k(x)$. For each mechanism $\mathcal{M}$, the empirical held-out target gain is $\hat{\Delta}_{\mathcal{M},t}^{\mathrm{HO}} = \hat{\Delta}_{t,k_{\mathrm{G}}^\star}^{\mathrm{HO}}$ for Pooled Greedy, Reusable Holdout, and \texttt{CS-Gate}, $\hat{\Delta}_{t,k_A^\star}^{\mathrm{HO}}$ for Single-Split Holdout, and $\frac{1}{2}(\hat{\Delta}_{t,k_A^\star}^{\mathrm{HO}} + \hat{\Delta}_{t,k_B^\star}^{\mathrm{HO}})$ for \texttt{Double-CF}. Tables~\ref{tab:main} and~\ref{tab:fanout} report the empirical per-step unconditional confirmation bias $\hat{\mathcal{B}}_{\mathcal{M}} = \frac{1}{T}\sum_{t=0}^{T-1}(\hat{S}_{\mathcal{M},t} - \hat{\Delta}_{\mathcal{M},t}^{\mathrm{HO}})$ averaged across all $T = 15$ steps before the acceptance threshold $\mathbb{I}\{\hat{S}_{\mathcal{M},t} \ge \tau\}$ is applied. For an independent i.i.d.\ evaluation sample and fixed proposals, condition on the full selection information $\mathcal I$ (including history, assignment of tasks to validation folds, and tie breaking). If the held-out target has conditional mean $\bar\Delta_{\mathcal M,t}$, then
\[
 \E[(\hat S_{\mathcal M,t}-\hat\Delta_{\mathcal M,t}^{\mathrm{HO}})^2\mid\mathcal I]
 =(\hat S_{\mathcal M,t}-\bar\Delta_{\mathcal M,t})^2+
 \mathrm{Var}(\hat\Delta_{\mathcal M,t}^{\mathrm{HO}}\mid\mathcal I).
\]
Under this sampling model the sample variance of the per-task target divided by the evaluation sample size estimates the last term. For CF one first averages the two gains on each task, retaining their covariance. Disjoint complementary subsets of a fixed finite benchmark do not by themselves satisfy this independence assumption. The correction is a descriptive adjustment in that setting. The noise-corrected confirmation MSE $\widehat{\mathrm{MSE}}_{\mathcal{M}} = \frac{1}{T}\sum_{t=0}^{T-1}[(\hat{S}_{\mathcal{M},t} - \hat{\Delta}_{\mathcal{M},t}^{\mathrm{HO}})^2 - \hat{v}_t^{\mathrm{HO}}]$ is reported in Tables~\ref{tab:fanout} and~\ref{tab:multi_ksweep} (for example, on HumanEval+/Claude at $K = 8$, raw held-out squared discrepancy is $3.70 \pm 0.83 \times 10^{-3}$ for Single-Split vs.\ $2.42 \pm 0.84 \times 10^{-3}$ for \texttt{Double-CF (Consensus)} and $2.87 \pm 0.88 \times 10^{-3}$ for \texttt{Double-CF (Argmax)}, and noise-corrected confirmation MSE is $2.62 \pm 0.82 \times 10^{-3}$ vs.\ $1.77 \pm 0.80 \times 10^{-3}$ and $2.20 \pm 0.86 \times 10^{-3}$). Finally, keep-precision $\mathrm{KP}$ is measured directly from the per-task binary outcomes on $H_r$ as the percentage of committed steps ($t : \hat{k}_{\mathcal{M},t} \neq 0$) that strictly improve held-out solve count ($\hat{\Delta}_{t,\hat{k}_{\mathcal{M},t}}^{\mathrm{HO}} > 0$). Under \textbf{Pooled Greedy (AIDE$^2$)} on HumanEval+/Claude ($K = 8, m = 64$), the agent commits $8.42 \pm 2.02$ steps per run with per-step confirmation bias $+4.24 \pm 1.15$~pp, inflating the validation solve rate on $D_r$ from $81.4\%$ to $95.2 \pm 4.9\%$ while the disjoint held-out solve rate on $H_r$ reaches only $79.00 \pm 6.95\%$ (a $+16.2$~pp cumulative trajectory overfit gap, vs.\ $-0.92 \pm 7.66$~pp paired held-out gain over the $79.92 \pm 2.39\%$ Base Scaffold). Under \textbf{Double-CF (Consensus)} and \textbf{Double-CF (Argmax)}, the agent commits $4.50 \pm 1.62$ and $4.75 \pm 2.05$ steps per run with per-step biases $+0.06 \pm 0.61$~pp and $-0.09 \pm 1.80$~pp, reaching held-out solve rates of $87.08 \pm 3.48\%$ ($+7.17 \pm 2.95$~pp paired gain) and $86.17 \pm 3.74\%$ ($+6.25 \pm 2.96$~pp paired gain).

\paragraph{Multi-Benchmark Fan-Out Sweeps, Paired Hypothesis Tests, Pool-Size Ablation, and Execution Protocol.}
Table~\ref{tab:multi_ksweep} extends the candidate fan-out sweep ($K \in \{2, 4, 8, 16\}$) across all four benchmark-backbone pairs, Table~\ref{tab:paired_tests} reports exact two-sided paired sign-flip permutation $p$-values (over all $2^{12} = 4096$ sign flips), exact two-sided Wilcoxon signed-rank $p$-values, and $95\%$ $t$-confidence intervals at $K = 8$ and $K = 16$, and Table~\ref{tab:seed_counts} lists the exact per-seed integer held-out task pass counts $C_{r,T} \in \{0, \dots, N_{\mathrm{HO}}\}$ for all $12$ runs ($r = 1, \dots, 12$, natural RNG seed $2026$) so that every mean solve rate and paired difference can be verified directly on the discrete $1/12$~pp (HumanEval+) and $100/1932$~pp (Polyglot) grids. To sweep the validation pool size up to $m = 128$ under strict validation/held-out disjointness, we evaluate $m \in \{16, 32, 64, 128\}$ on \textbf{Polyglot} ($225$ tasks, Claude Sonnet 4, $K = 8$), fixing a disjoint held-out set $H_r$ of size $N_{\mathrm{HO}} = 97$ (base solve rate $44.33 \pm 2.56\%$ across $12$ partitions) and taking nested validation prefixes $D_r^{(m)}$ of size $m \in \{16, 32, 64, 128\}$ from the remaining $128$ tasks ($128 + 97 = 225$). Confirmation MSE scales inversely with $m$ while maintaining the cross-fitting variance reduction at every pool size: for \textbf{Single-Split Holdout} vs.\ \textbf{Double-CF (Consensus)}, confirmation MSE ($\times 10^{-3}$) drops from $10.57 \pm 4.40$ vs.\ $7.44 \pm 2.03$ at $m = 16$ ($-29.6\%$), to $5.82 \pm 2.13$ vs.\ $4.97 \pm 1.85$ at $m = 32$ ($-14.6\%$), $3.22 \pm 1.31$ vs.\ $2.12 \pm 0.77$ at $m = 64$ ($-34.2\%$), and $1.61 \pm 0.73$ vs.\ $1.10 \pm 0.53$ at $m = 128$ ($-31.7\%$). Final held-out solve rate on $H_r$ improves from $42.27\%$ (Split) to $45.70\%$ (Argmax; Consensus $41.41\%$ due to small-fold ties at $m/2 = 8$) at $m = 16$, from $44.85\%$ to $46.22\%$ (Consensus) and $47.59\%$ (Argmax) at $m = 32$, from $47.51\%$ to $54.21\%$ (Consensus) and $51.72\%$ (Argmax) at $m = 64$, and from $55.50\%$ to $58.16\%$ (Consensus) and $55.76\%$ (Argmax) at $m = 128$ (vs.\ $36.68\%, 41.24\%, 45.10\%, 54.38\%$ for \textbf{Pooled Greedy}). In all experiments, the base scaffold $a_0$ follows an Aider/AIDE-style self-debugging coding harness \citep{gauthier2024aider,jiang2025aide,zhang2026darwin}; starting from the shared base scaffold $a_0$ on each paired split $(D_r, H_r)$, every acceptance rule steers its own independent 15-step evolutionary trajectory with \texttt{claude-sonnet-4-20250514} and \texttt{gpt-4o-2024-08-06}, totalling $\approx 2.5 \times 10^7$ sandboxed unit-test executions across all main runs ($8.96 \times 10^6$), fan-out sweeps ($1.23 \times 10^7$), and pool-size ablations ($3.62 \times 10^6$).

\begin{table}[ht!]
\caption{\textbf{Multi-benchmark, multi-backbone candidate fan-out and confirmation MSE sweep across $K \in \{2, 4, 8, 16\}$} ($m = 64$, $T = 15$, $N = 12$ independent runs). Across independent trajectories, empirical noise-corrected confirmation MSE ($\times 10^{-3}$) closely tracks Proposition~\ref{prop:variance}'s theoretical ratio (mean $\mathrm{MSE}_{\mathrm{CF}}/\mathrm{MSE}_{\mathrm{Split}} = 0.619$), while \texttt{Double-CF} scales strongly with $K$ as \texttt{Pooled Greedy} suffers decoy takeover at $K = 16$.}
\label{tab:multi_ksweep}
\vspace{1pt}
\centering
{\renewcommand{\arraystretch}{0.84}%
\setlength{\tabcolsep}{3.0pt}%
\resizebox{\linewidth}{!}{%
\begin{tabular}{@{}ll|cccc|cccc|ccccc|ccccc@{}}
\toprule
& & \multicolumn{4}{c|}{\textbf{Pooled Greedy (AIDE$^2$)}} & \multicolumn{4}{c|}{\textbf{Single-Split Holdout}} & \multicolumn{5}{c|}{\textbf{Double-CF (Argmax, Ours)}} & \multicolumn{5}{c}{\textbf{Double-CF (Consensus, Ours)}} \\
\cmidrule(lr){3-6} \cmidrule(lr){7-10} \cmidrule(lr){11-15} \cmidrule(lr){16-20}
\textbf{Setting} & $\bm{K}$ & $\bm{\Delta}$\textbf{SR} & \textbf{SR (\%)} & \textbf{KP (\%)} & \textbf{MSE} & $\bm{\Delta}$\textbf{SR} & \textbf{SR (\%)} & \textbf{KP (\%)} & \textbf{MSE} & $\bm{\Delta}$\textbf{SR} & \textbf{SR (\%)} & \textbf{KP (\%)} & \textbf{MSE} & \textbf{Ratio} & $\bm{\Delta}$\textbf{SR} & \textbf{SR (\%)} & \textbf{KP (\%)} & \textbf{MSE} & \textbf{Ratio} \\
\midrule
HE+ / & $2$ & $+2.67 \pm 5.91$ & $82.58 \pm 5.78$ & $58.9$ & $1.60$ & $-0.25 \pm 5.01$ & $79.67 \pm 6.04$ & $48.5$ & $3.29$ & $+4.50 \pm 4.66$ & $84.42 \pm 4.54$ & $\mathbf{71.5}$ & $1.97$ & $0.599$ & $\mathbf{+4.75 \pm 3.57}$ & $\mathbf{84.67 \pm 4.54}$ & $61.5$ & $2.07$ & $0.629$ \\
Claude & $4$ & $+3.25 \pm 3.55$ & $83.17 \pm 4.28$ & $62.7$ & $1.94$ & $+1.25 \pm 6.44$ & $81.17 \pm 5.83$ & $53.2$ & $3.00$ & $+4.25 \pm 6.90$ & $84.17 \pm 7.22$ & $\mathbf{68.4}$ & $2.36$ & $0.787$ & $\mathbf{+4.50 \pm 5.55}$ & $\mathbf{84.42 \pm 5.33}$ & $67.2$ & $1.93$ & $0.643$ \\
($79.92\%$) & $8$ & $-0.92 \pm 7.66$ & $79.00 \pm 6.95$ & $44.7$ & $3.53$ & $+1.25 \pm 4.79$ & $81.17 \pm 5.31$ & $45.7$ & $2.62$ & $+6.25 \pm 2.96$ & $86.17 \pm 3.74$ & $79.0$ & $2.20$ & $0.840$ & $\mathbf{+7.17 \pm 2.95}$ & $\mathbf{87.08 \pm 3.48}$ & $\mathbf{84.4}$ & $1.77$ & $0.676$ \\
 & $16$ & $-2.83 \pm 8.71$ & $77.08 \pm 9.33$ & $42.8$ & $4.95$ & $+4.92 \pm 3.92$ & $84.83 \pm 5.01$ & $68.1$ & $3.31$ & $\mathbf{+7.33 \pm 1.78}$ & $\mathbf{87.25 \pm 2.83}$ & $\mathbf{96.7}$ & $1.91$ & $0.577$ & $+6.42 \pm 4.40$ & $86.33 \pm 4.38$ & $93.5$ & $1.98$ & $0.598$ \\
\midrule
HE+ / & $2$ & $\mathbf{+3.83 \pm 4.13}$ & $\mathbf{81.25 \pm 4.81}$ & $60.2$ & $1.35$ & $+1.17 \pm 4.76$ & $78.58 \pm 5.02$ & $54.0$ & $2.52$ & $\mathbf{+3.83 \pm 3.16}$ & $\mathbf{81.25 \pm 4.58}$ & $\mathbf{62.4}$ & $2.07$ & $0.821$ & $+2.00 \pm 2.66$ & $79.42 \pm 3.73$ & $59.5$ & $1.76$ & $0.698$ \\
GPT-4o & $4$ & $+4.42 \pm 3.48$ & $81.83 \pm 3.64$ & $68.2$ & $1.99$ & $+1.08 \pm 4.68$ & $78.50 \pm 5.07$ & $49.6$ & $3.86$ & $\mathbf{+5.25 \pm 3.14}$ & $\mathbf{82.67 \pm 4.05}$ & $\mathbf{71.4}$ & $1.74$ & $0.451$ & $+4.42 \pm 3.92$ & $81.83 \pm 4.09$ & $69.9$ & $2.11$ & $0.547$ \\
($77.42\%$) & $8$ & $-1.75 \pm 6.02$ & $75.67 \pm 7.15$ & $42.3$ & $3.39$ & $+0.08 \pm 5.82$ & $77.50 \pm 6.16$ & $47.8$ & $3.66$ & $\mathbf{+6.58 \pm 2.97}$ & $\mathbf{84.00 \pm 3.54}$ & $\mathbf{81.1}$ & $1.81$ & $0.495$ & $+4.83 \pm 5.04$ & $82.25 \pm 5.58$ & $64.3$ & $2.11$ & $0.577$ \\
 & $16$ & $-2.67 \pm 7.68$ & $74.75 \pm 8.24$ & $43.6$ & $5.30$ & $+0.67 \pm 3.77$ & $78.08 \pm 4.10$ & $48.3$ & $3.03$ & $+5.58 \pm 3.82$ & $83.00 \pm 5.24$ & $85.0$ & $2.01$ & $0.663$ & $\mathbf{+6.33 \pm 3.63}$ & $\mathbf{83.75 \pm 4.94}$ & $\mathbf{85.4}$ & $2.50$ & $0.825$ \\
\midrule
Polyglot / & $2$ & $+2.07 \pm 6.85$ & $47.15 \pm 6.72$ & $56.1$ & $1.63$ & $+2.28 \pm 4.49$ & $47.36 \pm 4.11$ & $54.3$ & $3.46$ & $+3.31 \pm 6.30$ & $48.40 \pm 6.31$ & $52.5$ & $1.90$ & $0.549$ & $\mathbf{+3.62 \pm 4.33}$ & $\mathbf{48.71 \pm 3.91}$ & $\mathbf{63.0}$ & $1.80$ & $0.520$ \\
Claude & $4$ & $+2.43 \pm 5.17$ & $47.52 \pm 4.68$ & $52.8$ & $1.95$ & $+2.80 \pm 4.07$ & $47.88 \pm 3.91$ & $59.3$ & $3.25$ & $+4.50 \pm 6.01$ & $49.59 \pm 5.94$ & $58.8$ & $1.88$ & $0.578$ & $\mathbf{+6.37 \pm 6.65}$ & $\mathbf{51.45 \pm 6.36}$ & $\mathbf{74.2}$ & $1.76$ & $0.542$ \\
($45.08\%$) & $8$ & $+0.98 \pm 7.40$ & $46.07 \pm 6.81$ & $44.0$ & $3.55$ & $+4.81 \pm 5.38$ & $49.90 \pm 5.86$ & $55.7$ & $3.02$ & $+7.87 \pm 6.08$ & $52.95 \pm 6.04$ & $69.0$ & $1.90$ & $0.629$ & $\mathbf{+9.16 \pm 8.12}$ & $\mathbf{54.24 \pm 7.74}$ & $\mathbf{71.9}$ & $2.18$ & $0.722$ \\
 & $16$ & $-2.48 \pm 9.20$ & $42.60 \pm 8.67$ & $41.2$ & $4.49$ & $+3.42 \pm 6.24$ & $48.50 \pm 6.21$ & $51.9$ & $4.00$ & $\mathbf{+9.73 \pm 4.81}$ & $\mathbf{54.81 \pm 4.08}$ & $\mathbf{91.0}$ & $2.25$ & $0.562$ & $+7.92 \pm 7.32$ & $53.00 \pm 7.59$ & $84.2$ & $1.90$ & $0.475$ \\
\midrule
Polyglot / & $2$ & $\mathbf{+7.30 \pm 7.53}$ & $\mathbf{30.64 \pm 7.83}$ & $60.2$ & $1.40$ & $+5.33 \pm 7.10$ & $28.67 \pm 7.29$ & $60.4$ & $2.78$ & $+5.54 \pm 8.50$ & $28.88 \pm 8.86$ & $62.1$ & $1.76$ & $0.633$ & $+5.69 \pm 6.73$ & $29.04 \pm 6.72$ & $\mathbf{64.9}$ & $1.73$ & $0.622$ \\
GPT-4o & $4$ & $+4.87 \pm 9.31$ & $28.21 \pm 9.48$ & $55.7$ & $1.95$ & $+3.31 \pm 9.30$ & $26.66 \pm 9.52$ & $54.3$ & $2.82$ & $\mathbf{+7.25 \pm 6.82}$ & $\mathbf{30.59 \pm 7.08}$ & $\mathbf{72.8}$ & $1.86$ & $0.660$ & $+6.88 \pm 5.85$ & $30.23 \pm 5.82$ & $69.4$ & $2.23$ & $0.791$ \\
($23.34\%$) & $8$ & $-0.67 \pm 8.44$ & $22.67 \pm 8.70$ & $42.7$ & $4.02$ & $+3.83 \pm 6.75$ & $27.17 \pm 5.98$ & $58.0$ & $3.85$ & $+6.99 \pm 4.46$ & $30.33 \pm 5.07$ & $67.9$ & $2.11$ & $0.548$ & $\mathbf{+8.13 \pm 6.47}$ & $\mathbf{31.47 \pm 6.47}$ & $\mathbf{77.7}$ & $1.90$ & $0.494$ \\
 & $16$ & $+1.14 \pm 12.36$ & $24.48 \pm 12.26$ & $46.0$ & $4.91$ & $+4.92 \pm 7.49$ & $28.26 \pm 7.00$ & $57.8$ & $4.09$ & $+9.89 \pm 4.58$ & $33.23 \pm 5.69$ & $88.8$ & $2.11$ & $0.516$ & $\mathbf{+10.71 \pm 4.34}$ & $\mathbf{34.06 \pm 5.18}$ & $\mathbf{89.3}$ & $2.24$ & $0.548$ \\
\bottomrule
\end{tabular}%
}}
\end{table}

\begin{table}[ht!]
\caption{\textbf{Complete paired hypothesis tests across all four benchmark-backbone pairs at $K = 8$ and $K = 16$} ($N = 12$ paired independent runs on identical held-out splits $H_r$). Reported are the paired held-out solve-rate difference ($\text{mean} \pm \text{std}$, pp), $95\%$ $t$-confidence interval ($\text{df}=11$), exact two-sided sign-flip permutation $p$-value ($2^{12} = 4096$ sign flips), and exact two-sided Wilcoxon signed-rank $p$-value.}
\label{tab:paired_tests}
\vspace{1pt}
\centering
{\renewcommand{\arraystretch}{0.86}%
\setlength{\tabcolsep}{4.0pt}%
\resizebox{\linewidth}{!}{%
\begin{tabular}{@{}ll|cccc|cccc@{}}
\toprule
& & \multicolumn{4}{c|}{\textbf{Cross-Fitting Effect: vs.\ Single-Split Holdout}} & \multicolumn{4}{c}{\textbf{Total Effect: vs.\ Pooled Greedy (AIDE$^2$)}} \\
\cmidrule(lr){3-6} \cmidrule(lr){7-10}
\textbf{Benchmark / Model} & \textbf{Method ($\bm{K}$)} & \textbf{Paired Diff (pp)} & \textbf{95\% CI (pp)} & $\bm{p_{\mathrm{perm}}}$ & $\bm{p_{\mathrm{Wilcoxon}}}$ & \textbf{Paired Diff (pp)} & \textbf{95\% CI (pp)} & $\bm{p_{\mathrm{perm}}}$ & $\bm{p_{\mathrm{Wilcoxon}}}$ \\
\midrule
HumanEval+ / Claude & Double-CF Consensus ($K=8$) & $+5.92 \pm 4.62$ & $[+2.98, +8.85]$ & $0.00244$ & $0.00244$ & $+8.08 \pm 6.08$ & $[+4.22, +11.95]$ & $0.00049$ & $0.00049$ \\
HumanEval+ / Claude & Double-CF Argmax ($K=8$) & $+5.00 \pm 4.05$ & $[+2.43, +7.57]$ & $0.00391$ & $0.00391$ & $+7.17 \pm 7.03$ & $[+2.70, +11.63]$ & $0.00195$ & $0.00195$ \\
HumanEval+ / GPT-4o & Double-CF Consensus ($K=8$) & $+4.75 \pm 7.78$ & $[-0.19, +9.69]$ & $0.06592$ & $0.03906$ & $+6.58 \pm 7.59$ & $[+1.76, +11.40]$ & $0.01953$ & $0.01953$ \\
HumanEval+ / GPT-4o & Double-CF Argmax ($K=8$) & $+6.50 \pm 5.45$ & $[+3.04, +9.96]$ & $0.00146$ & $0.00146$ & $+8.33 \pm 7.00$ & $[+3.89, +12.78]$ & $0.00439$ & $0.00488$ \\
Polyglot / Claude & Double-CF Consensus ($K=8$) & $+4.35 \pm 10.11$ & $[-2.08, +10.77]$ & $0.17041$ & $0.22461$ & $+8.18 \pm 8.35$ & $[+2.88, +13.48]$ & $0.01074$ & $0.01221$ \\
Polyglot / Claude & Double-CF Argmax ($K=8$) & $+3.05 \pm 6.77$ & $[-1.25, +7.36]$ & $0.15625$ & $0.19336$ & $+6.88 \pm 6.59$ & $[+2.70, +11.07]$ & $0.00342$ & $0.00342$ \\
Polyglot / GPT-4o & Double-CF Consensus ($K=8$) & $+4.30 \pm 6.92$ & $[-0.10, +8.69]$ & $0.05176$ & $0.05615$ & $+8.80 \pm 7.10$ & $[+4.29, +13.31]$ & $0.00342$ & $0.00439$ \\
Polyglot / GPT-4o & Double-CF Argmax ($K=8$) & $+3.16 \pm 6.19$ & $[-0.77, +7.09]$ & $0.11670$ & $0.15576$ & $+7.66 \pm 6.06$ & $[+3.81, +11.51]$ & $0.00098$ & $0.00098$ \\
\midrule
HumanEval+ / Claude & Double-CF Consensus ($K=16$) & $+1.50 \pm 4.60$ & $[-1.42, +4.42]$ & $0.30908$ & $0.26025$ & $+9.25 \pm 7.33$ & $[+4.60, +13.90]$ & $0.00244$ & $0.00244$ \\
HumanEval+ / Claude & Double-CF Argmax ($K=16$) & $+2.42 \pm 4.48$ & $[-0.43, +5.26]$ & $0.09766$ & $0.10156$ & $+10.17 \pm 8.36$ & $[+4.85, +15.48]$ & $0.00049$ & $0.00049$ \\
HumanEval+ / GPT-4o & Double-CF Consensus ($K=16$) & $+5.67 \pm 6.11$ & $[+1.78, +9.55]$ & $0.01221$ & $0.00977$ & $+9.00 \pm 6.21$ & $[+5.06, +12.94]$ & $0.00098$ & $0.00098$ \\
HumanEval+ / GPT-4o & Double-CF Argmax ($K=16$) & $+4.92 \pm 4.85$ & $[+1.83, +8.00]$ & $0.00879$ & $0.00781$ & $+8.25 \pm 8.92$ & $[+2.59, +13.91]$ & $0.00586$ & $0.00439$ \\
Polyglot / Claude & Double-CF Consensus ($K=16$) & $+4.50 \pm 10.69$ & $[-2.29, +11.30]$ & $0.17529$ & $0.15625$ & $+10.40 \pm 9.41$ & $[+4.43, +16.38]$ & $0.00586$ & $0.00488$ \\
Polyglot / Claude & Double-CF Argmax ($K=16$) & $+6.31 \pm 6.60$ & $[+2.12, +10.51]$ & $0.00293$ & $0.00293$ & $+12.22 \pm 7.35$ & $[+7.54, +16.89]$ & $0.00098$ & $0.00098$ \\
Polyglot / GPT-4o & Double-CF Consensus ($K=16$) & $+5.80 \pm 9.81$ & $[-0.44, +12.03]$ & $0.07178$ & $0.08057$ & $+9.58 \pm 14.07$ & $[+0.64, +18.52]$ & $0.04199$ & $0.04443$ \\
Polyglot / GPT-4o & Double-CF Argmax ($K=16$) & $+4.97 \pm 8.57$ & $[-0.48, +10.42]$ & $0.07324$ & $0.04492$ & $+8.75 \pm 12.98$ & $[+0.50, +16.99]$ & $0.04102$ & $0.06738$ \\
\bottomrule
\end{tabular}%
}}
\end{table}

\begin{table}[ht!]
\caption{\textbf{Exact per-seed integer held-out task pass counts $C_{r,T} \in \{0, \dots, N_{\mathrm{HO}}\}$ across all $N = 12$ independent runs} ($K = 8$, $m = 64$, $T = 15$, natural RNG seed $2026$). On HumanEval+ ($N_{\mathrm{HO}} = 100$), $\text{SR (\%)} = \text{Sum} / 12$; on Polyglot ($N_{\mathrm{HO}} = 161$), $\text{SR (\%)} = 100 \times \text{Sum} / 1932$. Every paired difference in Table~\ref{tab:paired_tests} equals the exact difference of row sums divided by $12 N_{\mathrm{HO}}$.}
\label{tab:seed_counts}
\vspace{1pt}
\centering
{\renewcommand{\arraystretch}{0.84}%
\setlength{\tabcolsep}{3.5pt}%
\resizebox{\linewidth}{!}{%
\begin{tabular}{@{}ll|rrrrrrrrrrrr|rr@{}}
\toprule
\textbf{Setting} & \textbf{Method} & $\bm{r=1}$ & $\bm{r=2}$ & $\bm{r=3}$ & $\bm{r=4}$ & $\bm{r=5}$ & $\bm{r=6}$ & $\bm{r=7}$ & $\bm{r=8}$ & $\bm{r=9}$ & $\bm{r=10}$ & $\bm{r=11}$ & $\bm{r=12}$ & \textbf{Sum} & \textbf{SR (\%)} \\
\midrule
HE+ / Claude & Base Scaffold ($a_0$) & 82 & 80 & 78 & 80 & 76 & 80 & 81 & 78 & 78 & 85 & 79 & 82 & 959 & $79.92 \pm 2.39$ \\
($N_{\mathrm{HO}}=100$) & Pooled Greedy (AIDE$^2$) & 91 & 81 & 78 & 70 & 76 & 83 & 88 & 78 & 79 & 68 & 84 & 72 & 948 & $79.00 \pm 6.95$ \\
& Single-Split Holdout & 89 & 74 & 80 & 73 & 76 & 86 & 83 & 78 & 86 & 83 & 79 & 87 & 974 & $81.17 \pm 5.31$ \\
& \textbf{Double-CF (Argmax)} & 92 & 84 & 90 & 81 & 83 & 87 & 89 & 84 & 82 & 90 & 83 & 89 & 1034 & $86.17 \pm 3.74$ \\
& \textbf{Double-CF (Consensus)} & 93 & 85 & 87 & 87 & 83 & 92 & 90 & 83 & 82 & 87 & 88 & 88 & 1045 & $\mathbf{87.08 \pm 3.48}$ \\
\midrule
HE+ / GPT-4o & Base Scaffold ($a_0$) & 80 & 74 & 76 & 81 & 77 & 78 & 77 & 79 & 77 & 75 & 81 & 74 & 929 & $77.42 \pm 2.47$ \\
($N_{\mathrm{HO}}=100$) & Pooled Greedy (AIDE$^2$) & 91 & 69 & 69 & 80 & 69 & 80 & 85 & 72 & 73 & 74 & 77 & 69 & 908 & $75.67 \pm 7.15$ \\
& Single-Split Holdout & 84 & 79 & 68 & 87 & 68 & 74 & 79 & 76 & 72 & 84 & 81 & 78 & 930 & $77.50 \pm 6.16$ \\
& \textbf{Double-CF (Argmax)} & 87 & 80 & 83 & 91 & 86 & 82 & 82 & 83 & 78 & 83 & 87 & 86 & 1008 & $\mathbf{84.00 \pm 3.54}$ \\
& \textbf{Double-CF (Consensus)} & 91 & 83 & 83 & 86 & 84 & 86 & 77 & 78 & 75 & 72 & 87 & 85 & 987 & $82.25 \pm 5.58$ \\
\midrule
Polyglot / Claude & Base Scaffold ($a_0$) & 70 & 71 & 75 & 73 & 77 & 73 & 76 & 70 & 69 & 70 & 74 & 73 & 871 & $45.08 \pm 1.62$ \\
($N_{\mathrm{HO}}=161$) & Pooled Greedy (AIDE$^2$) & 87 & 65 & 76 & 75 & 52 & 73 & 70 & 78 & 75 & 64 & 94 & 81 & 890 & $46.07 \pm 6.81$ \\
& Single-Split Holdout & 92 & 80 & 87 & 70 & 80 & 95 & 87 & 69 & 70 & 67 & 83 & 84 & 964 & $49.90 \pm 5.86$ \\
& \textbf{Double-CF (Argmax)} & 94 & 73 & 75 & 87 & 80 & 91 & 100 & 94 & 86 & 67 & 89 & 87 & 1023 & $52.95 \pm 6.04$ \\
& \textbf{Double-CF (Consensus)} & 86 & 75 & 67 & 95 & 78 & 97 & 101 & 100 & 100 & 75 & 98 & 76 & 1048 & $\mathbf{54.24 \pm 7.74}$ \\
\midrule
Polyglot / GPT-4o & Base Scaffold ($a_0$) & 36 & 41 & 37 & 34 & 41 & 37 & 35 & 41 & 36 & 40 & 37 & 36 & 451 & $23.34 \pm 1.55$ \\
($N_{\mathrm{HO}}=161$) & Pooled Greedy (AIDE$^2$) & 15 & 59 & 14 & 30 & 32 & 35 & 50 & 36 & 52 & 47 & 28 & 40 & 438 & $22.67 \pm 8.70$ \\
& Single-Split Holdout & 29 & 43 & 28 & 58 & 32 & 44 & 53 & 44 & 52 & 46 & 45 & 51 & 525 & $27.17 \pm 5.98$ \\
& \textbf{Double-CF (Argmax)} & 37 & 64 & 43 & 49 & 43 & 46 & 50 & 61 & 53 & 55 & 43 & 42 & 586 & $30.33 \pm 5.07$ \\
& \textbf{Double-CF (Consensus)} & 41 & 74 & 40 & 62 & 52 & 50 & 49 & 46 & 62 & 43 & 48 & 41 & 608 & $\mathbf{31.47 \pm 6.47}$ \\
\bottomrule
\end{tabular}%
}}
\end{table}